\documentclass{article} 
\usepackage{iclr2027_conference,times}

\usepackage{amsmath,amsfonts,bm}

\def\eqref#1{equation~\ref{#1}}

\def\1{\bm{1}}

\DeclareMathAlphabet{\mathsfit}{\encodingdefault}{\sfdefault}{m}{sl}
\SetMathAlphabet{\mathsfit}{bold}{\encodingdefault}{\sfdefault}{bx}{n}

\usepackage{hyperref}
\usepackage{url}
\usepackage{booktabs}
\usepackage{graphicx}
\usepackage[table]{xcolor}
\usepackage{multirow}
\usepackage{pifont}
\usepackage{wrapfig}
\usepackage{capt-of}

\definecolor{asreidheader}{RGB}{232,232,232}
\definecolor{asreidours}{RGB}{232,242,252}
\definecolor{asreidref}{RGB}{0,92,153}

\title{\raggedright OSFAL: Orthogonal Cross-Spectral Feature Alignment and Layer-Localized Cross-View Learning for Any-Scenario Person Re-Identification}

\author{Yujian Zhao, Haoxuan Xu, Hankun Liu, Bo Li, Guanglin Niu\thanks{Corresponding author: \href{mailto:beihangngl@buaa.edu.cn}{\texttt{beihangngl@buaa.edu.cn}}.}\\[4pt]
\normalfont\small\textcolor{asreidref}{\url{https://github.com/yjzhao1019/ICLR-2027-OSFAL}}}
\hypersetup{hidelinks,
  pdftitle={OSFAL: Orthogonal Cross-Spectral Feature Alignment and Layer-Localized Cross-View Learning for Any-Scenario Person Re-Identification},
  pdfauthor={Yujian Zhao, Haoxuan Xu, Hankun Liu, Bo Li, Guanglin Niu}
}
\iclrfinalcopy
\begin{document}

\maketitle

\begin{abstract}

In Any-Scenario Person Re-Identification (AS-ReID), a unified model must retrieve identities across spectral modalities and aerial--ground views. However, existing methods handle these variations through joint scenario alignment without explicitly accounting for their distinct characteristics, potentially limiting retrieval performance. To address this limitation, we propose OSFAL, which combines modality-specific orthogonal alignment with layer-localized cross-view learning to mitigate spectral and view discrepancies through distinct mechanisms. Specifically, Orthogonal Cross-Spectral Feature Alignment (OCSFA) combines orthogonal rotations with mean alignment to map features from different spectral modalities into a shared reference coordinate system while preserving within-modality Euclidean distances. We learn these transformations by encouraging the modality--view prototypes of each identity to agree with an identity consensus prototype. Layer-Localized Cross-View Learning (LLCVL) compares within-view and cross-view similarities across encoder blocks, together with cross-view identity matching accuracy, to locate a key supervision boundary. Bidirectional cross-view contrastive learning is then applied at the selected block output within each modality. Experiments on WHU-MARS show that OSFAL improves retrieval performance
across different evaluation protocols, achieving +5.0\% gain in Rank-1 accuracy over the baseline on WHU-MARS-1000.

\end{abstract}
\section{Introduction}
\label{sec:introduction}
\begin{wrapfigure}{r}{0.45\textwidth}
    \centering
    \includegraphics[width=\linewidth]{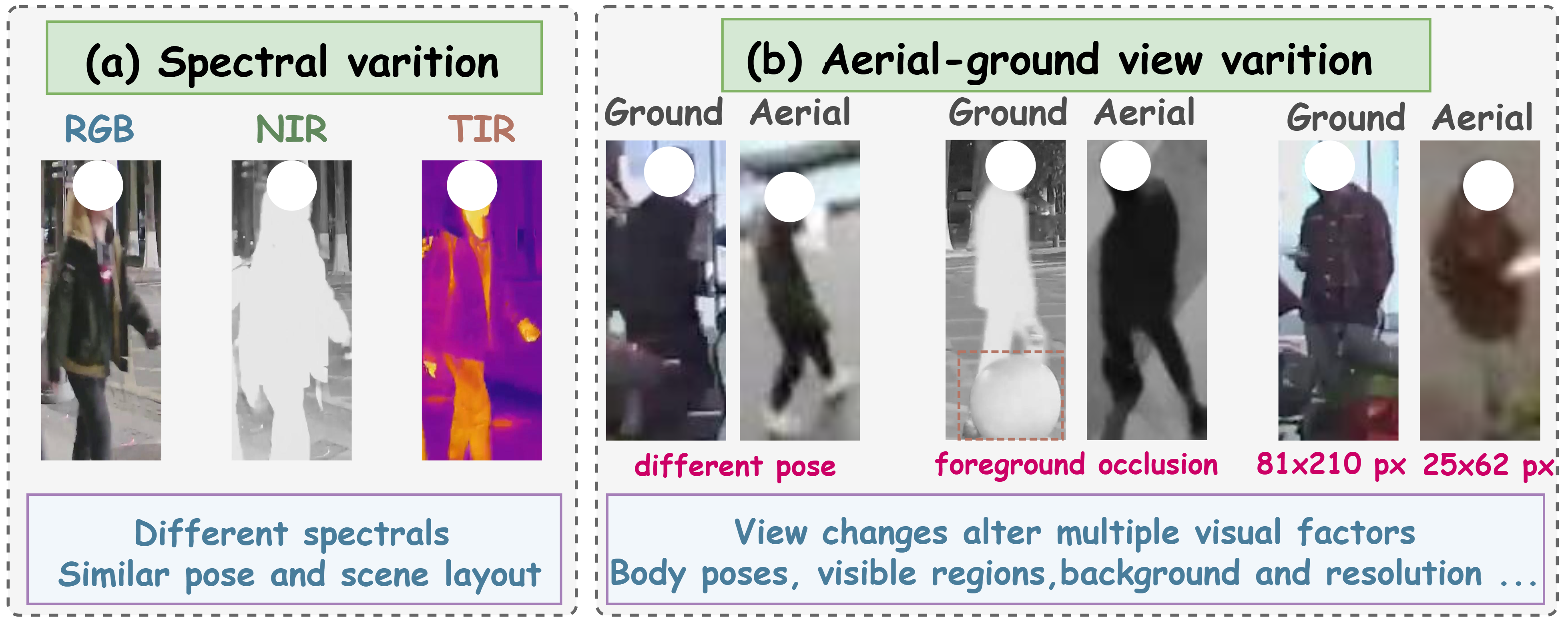}
    \caption{Examples of spectral and view variations.
(a) Paired spectral observations share similar pose and scene layout.
(b) Aerial--ground observations of the same identity differ in pose,
occlusion, and image resolution.}
    \label{fig:intro}
\end{wrapfigure}

Person re-identification (ReID) aims to retrieve observations of the same
person across non-overlapping cameras~\citep{ye2021deep,luo2019bag,he2024instruct,leng2019survey,lin2025vision}. Cross-modality ReID aims to match identities across different spectral
modalities by reducing sensor-dependent appearance
discrepancies~\citep{zuo2026reid5o,zheng2022visible,kim2023partmix,wang2022optimal,yang2024shallow,jiang2022cross,ren2024implicit}.
Aerial--ground ReID focuses on matching identities between ground
cameras and aerial platforms despite changes in viewpoint, scale,
and occlusion~\citep{zhang2024view,wang2025secap,nguyen2024ag,wang2026sd,zheng2026semantic,li2026gsalign}. In Any-Scenario Person Re-Identification
(AS-ReID), these challenges coexist: a single model must match a query
from any spectral modality and viewpoint against a heterogeneous gallery
containing all available conditions~\citep{whu-mars}. The representation
must therefore accommodate substantial appearance changes within each
identity while distinguishing different identities across scenarios.

However, existing scenario-level alignment methods primarily mitigate
spectral and view discrepancies through feature aggregation and
identity-level alignment~\citep{whu-mars}. This design lacks alignment mechanisms tailored to the different structures of spectral and view variations, potentially limiting  retrieval performance~\citep{ha2025multi,wang2024top}. As illustrated in Fig.~\ref{fig:intro}, spectral and view variations arise from distinct imaging mechanisms. Paired spectral observations largely preserve viewpoint, pose, and scene content while changing the sensing spectrum~\citep{wu2017rgb,nguyen2017person,zhang2023diverse}, whereas Ground and Aerial observations introduce spatial misalignment, scale differences, and varying occlusions~\citep{khalid2025bridging,yang2026vir}.
This distinction motivates alignment mechanisms tailored to each source
of variation. We therefore propose Orthogonal cross-Spectral Feature Alignment and Layer-localized cross-view learning (OSFAL) method, which combines modality-specific
orthogonal alignment with layer-localized cross-view learning to
mitigate spectral and view discrepancies through distinct mechanisms.

We introduce Orthogonal Cross-Spectral Feature Alignment (OCSFA),
motivated by AS-ReID evaluation using cosine similarity or Euclidean
distance between $\ell_2$-normalized features. Since test-time retrieval depends on feature directions rather than
magnitudes, we focus on adjusting feature orientations. Orthogonal
rotations provide a natural mechanism: by their algebraic properties,
they change vector directions without altering vector lengths~\citep{trockman2021orthogonalizing,qiu2023controlling}.
We therefore learn modality-specific orthogonal rotations to adjust
cross-spectral relationships while preserving norms and
within-modality angles.
To also align feature centers, OCSFA subtracts the source-modality mean,
rotates the centered features into the reference coordinates, and adds
the reference mean. This affine transformation preserves within-modality
Euclidean distances before normalization. We learn the transformations
by encouraging the modality--view prototypes of each identity to agree
with an identity consensus prototype~\citep{shi2024multi}.

A natural extension of this idea is to introduce view-specific orthogonal
rotations. However, aerial--ground differences involve changes in body
orientation, occlusion, spatial layout, and image resolution, making
them difficult to model using a single global orthogonal transformation.
Related methods tackle this complexity through view-decoupled
architectures and adaptive prompts~\citep{zhang2024view,wang2025secap},
highlighting the importance of learning view-robust representations
within the network. We therefore introduce Layer-Localized Cross-View
Learning (LLCVL). Specifically, we construct block-wise statistics to
examine how representations evolve along the encoder depth~\citep{raghu2021vision}.
Our analysis suggests that within-view identity consistency develops
earlier, whereas substantial reductions in cross-view discrepancy
occur in deeper blocks~\citep{raghu2021vision}. Guided by this observation, LLCVL locates
the key block boundary for cross-view learning. We then apply bidirectional cross-view contrastive supervision at this
boundary within each modality to improve aerial--ground identity matching~\citep{radford2021learning,shi2024learning,yu2024representation}. Together, OCSFA and LLCVL combine spectral alignment at the encoder
output with targeted cross-view supervision within the network.

Our main contributions are summarized as follows:
(1) We propose OSFAL, a unified AS-ReID framework that explicitly handles
spectral and view discrepancies through distinct, complementary mechanisms.
(2) We introduce OCSFA, which combines modality-specific orthogonal
rotations, mean alignment, and identity-wise prototype consistency
while preserving within-modality Euclidean distances before normalization.
(3) We develop LLCVL, which locates a key block boundary in the network
and applies bidirectional cross-view contrastive supervision within each
modality, without adding an inference branch.
(4) Experiments on WHU-MARS demonstrate consistent
improvements across multiple evaluation protocols, including an approximately
5.0 \% Rank-1 gain over the UAD baseline on WHU-MARS-1000.

An extended discussion of related work is provided in
Appendix~\ref{app:related_work}.

\section{Method}

OSFAL models spectral and view variations through two distinct mechanisms.
Orthogonal Cross-Spectral Feature Alignment (OCSFA) maps modality-specific features into a common spectral coordinate system while preserving their within-modality geometry. Layer-Localized Cross-View Learning (LLCVL) identifies the network boundary at which view-dependent representations begin to change and then applies cross-view supervision at that boundary. Figure~\ref{fig:overview} illustrates the framework.

\subsection{Preliminaries}
\label{sec:preliminaries}
\subsubsection{AS-ReID formulation}

Let $\mathcal{M}=\{\mathrm{RGB},\mathrm{NIR},\mathrm{TIR}\}$ and
$\mathcal{V}=\{\mathrm{G},\mathrm{A}\}$ denote the modality and view sets,
respectively. Their Cartesian product
$\mathcal{S}=\mathcal{M}\times\mathcal{V}$ defines the scenario space. 
Each sample is represented as $(\mathbf{x}_i,y_i,s_i,c_i)$, where
$\mathbf{x}_i\in\mathcal{X}$ is an image, $y_i\in\mathcal{Y}$ is its
identity, $s_i=(m_i,v_i)\in\mathcal{S}$ is its scenario with
$m_i\in\mathcal{M}$ and $v_i\in\mathcal{V}$, and
$c_i\in\mathcal{K}$ is its camera index. A shared encoder $f_\theta:\mathcal{X}\rightarrow\mathbb{R}^{d}$ produces
the retrieval feature
$
    \mathbf{z}_i=f_\theta(\mathbf{x}_i).
    \label{eq:backbone_embedding}
$
We instantiate $f_\theta$ with either a ViT~\citep{dosovitskiy2020image},
using its final class token, or a ResNet~\citep{he2016deep}, using its
global-average-pooled output. Retrieval uses cosine similarity or,
equivalently for $\ell_2$-normalized features, Euclidean distance. 

Let $\mathcal{Q}$ and $\mathcal{G}$ denote the query and gallery sets,
respectively. Under the AS-ReID protocol, both sets span the complete
scenario space $\mathcal{S}$, and each query is matched against samples
from all admissible scenarios after excluding those captured by the same
camera. Conventional protocols, including VI-ReID, AG-ReID, MM-ReID, and
traditional ReID, are obtained by restricting the scenario subsets of
$\mathcal{Q}$ and $\mathcal{G}$ accordingly.

\begin{figure}[t]
    \centering
    \includegraphics[width=\linewidth]{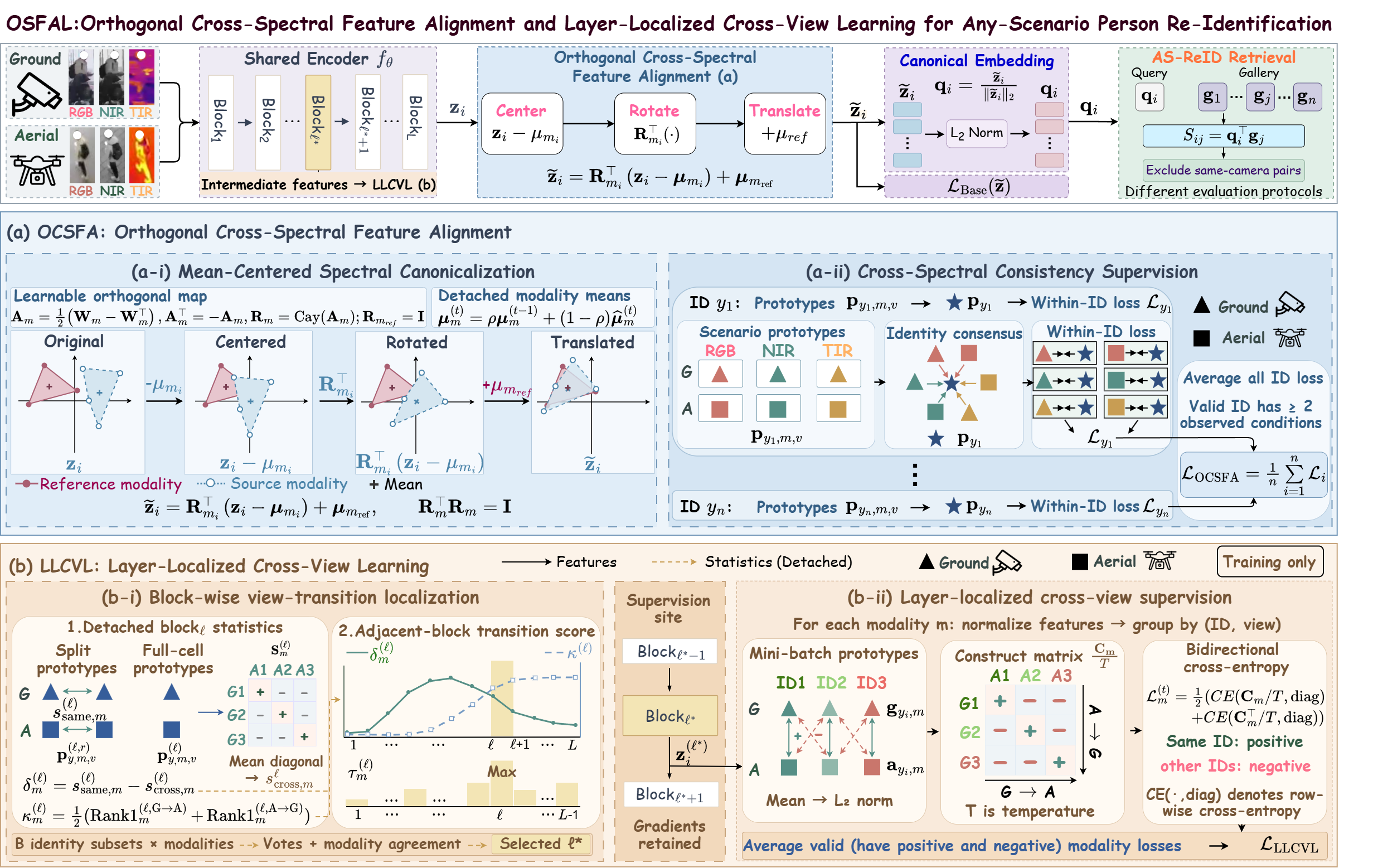}
    \caption{Overview of the proposed OSFAL framework. (a) OCSFA aligns spectral features through mean centering,
orthogonal rotation, and translation to the reference mean, and
enforces prototype consistency within each identity. (b) LLCVL uses detached statistics to select a block boundary
by voting, then applies bidirectional cross-view contrastive
supervision within each modality. Inference uses the normalized OCSFA output; LLCVL is training-only.}
    \label{fig:overview}
\end{figure}

\subsubsection{Algebraic foundations of orthogonal transformations}
\label{sec:orthogonal_prelim}

\textbf{Orthogonal isometries.}
A matrix $\mathbf{R}\in\mathbb{R}^{d\times d}$ is orthogonal if
$\mathbf{R}^{\top}\mathbf{R}=\mathbf{I}_d$. For any two vectors
$\mathbf{a}_i,\mathbf{a}_j\in\mathbb{R}^{d}$, applying the same orthogonal
transformation preserves their inner product and Euclidean distance:
\begin{equation}
\begin{aligned}
(\mathbf{R}\mathbf{a}_i)^{\top}(\mathbf{R}\mathbf{a}_j)
=\mathbf{a}_i^{\top}\mathbf{a}_j, \qquad
\left\|\mathbf{R}\mathbf{a}_i-\mathbf{R}\mathbf{a}_j\right\|_2
=\left\|\mathbf{a}_i-\mathbf{a}_j\right\|_2.
\end{aligned}
\label{eq:orthogonal_isometry}
\end{equation}
Orthogonal transformations also preserve vector norms and cosine
similarities. They therefore act as isometries, reorienting the coordinate
system without scaling, shearing, or collapsing the original feature
geometry.

\textbf{Dense Cayley parameterization.}
The Cayley transform provides a differentiable parameterization of
orthogonal matrices~\citep{trockman2021orthogonalizing,qiu2025orthogonal}. Given an unconstrained matrix
$\mathbf{W}\in\mathbb{R}^{d\times d}$, we first construct a skew-symmetric
generator
\begin{equation}
\mathbf{A}
=
\frac{1}{2}\left(\mathbf{W}-\mathbf{W}^{\top}\right),
\qquad
\mathbf{A}^{\top}=-\mathbf{A}.
\label{eq:skew_generator}
\end{equation}
Its Cayley transform is defined as
$
\mathbf{R}
=
\operatorname{Cay}(\mathbf{A})
=
(\mathbf{I}_d+\mathbf{A})^{-1}
(\mathbf{I}_d-\mathbf{A}).
\label{eq:cayley_transform}
$
For a real skew-symmetric $\mathbf{A}$, $\mathbf{I}_d+\mathbf{A}$ is
invertible, and the resulting matrix satisfies
\begin{equation}
\mathbf{R}^{\top}\mathbf{R}=\mathbf{I}_d,
\qquad
\mathbf{R}^{-1}=\mathbf{R}^{\top}.
\label{eq:cayley_orthogonality}
\end{equation}
Consequently, $\operatorname{rank}(\mathbf{R})=d$. Detailed derivations of the isometric properties and the dense
Cayley parameterization are provided in
Appendix~\ref{app:orthogonal_derivations}.

\subsection{Orthogonal Cross-Spectral Feature Alignment}
\label{sec:ocsfa}

OCSFA maps features from different spectral modalities into a common
coordinate system. Specifically, it combines a modality-specific orthogonal
transformation with mean translation: the former corrects differences in
feature orientation while preserving the geometry established in
Equation~\ref{eq:orthogonal_isometry}, and the latter aligns
modality-dependent feature centers. We first define the orthogonal mapping
with respect to a reference modality and then derive the complete
canonicalization operation.

\subsubsection{Reference-modality orthogonal mapping}

Among the three spectral modalities, we select an arbitrary modality
$m_{\mathrm{ref}}\in\mathcal{M}$ as the reference and use its feature
coordinate system as the canonical spectral space.  Each modality
$m\in\mathcal{M}$ is associated with an orthogonal matrix
$\mathbf{R}_m\in\mathbb{R}^{d\times d}$, and the reference transformation
is fixed as
$
    \mathbf{R}_{m_{\mathrm{ref}}}=\mathbf{I}_d.
    \label{eq:reference_spectral_map}
$
For every non-reference modality, $\mathbf{R}_m$ is constructed from a
learnable skew-symmetric generator using the Cayley transform in
Equation~\ref{eq:cayley_transform}. We define the direction of $\mathbf{R}_m$ from the reference coordinate
system to that of modality $m$. Therefore, a feature direction expressed
in modality-$m$ coordinates is mapped back to the canonical system by
$\mathbf{R}_m^{-1}$. Orthogonality gives
$\mathbf{R}_m^{-1}=\mathbf{R}_m^{\top}$, avoiding the need to learn a
separate inverse transformation.

\subsubsection{Mean-centered spectral canonicalization}

The orthogonal matrices model differences in feature orientation. However,
rotating a feature directly about the origin also rotates the center of its
modality distribution. In general, the resulting center
$\mathbf{R}_m^{\top}\boldsymbol{\mu}_m$ does not coincide with the center
of the reference modality. Cross-spectral canonicalization must therefore
account for both the orientation and center of each modality distribution.

At iteration $t$, let $\mathcal{B}^{(t)}$ denote the set of sample indices
in the current mini-batch and define its modality-$m$ subset as
$
    \mathcal{B}_m^{(t)}
    =
    \left\{
        i\in\mathcal{B}^{(t)}
        \mid m_i=m
    \right\}.
    \label{eq:modality_batch_subset}
$
The corresponding batch mean is
$
    \widehat{\boldsymbol{\mu}}_m^{(t)}
    =
    \frac{1}{|\mathcal{B}_m^{(t)}|}
    \sum_{i\in\mathcal{B}_m^{(t)}}
    \operatorname{sg}\!\left[\mathbf{z}_i\right],
$
where $\operatorname{sg}[\cdot]$ denotes stop-gradient. We update the
running feature center of modality $m$ using
$
    \boldsymbol{\mu}_m^{(t)}
    =
    \rho\boldsymbol{\mu}_m^{(t-1)}
    +(1-\rho)\widehat{\boldsymbol{\mu}}_m^{(t)},
$
where $\rho\in[0,1)$ is the momentum coefficient. A modality mean is
initialized by its first available batch estimate and remains unchanged
when $\mathcal{B}_m^{(t)}$ is empty.

Given these modality statistics, we construct the canonicalization in
three conceptual steps. We first subtract the source-modality center so
that the orthogonal transformation acts on the sample displacement rather
than on its absolute position. We then rotate this centered displacement
into the reference coordinate system using
$\mathbf{R}_{m_i}^{\top}$. Finally, we add the reference-modality center,
yielding
\begin{equation}
    \widetilde{\mathbf{z}}_i^{(t)}
    =
    \mathbf{R}_{m_i}^{\top}
    \left(
        \mathbf{z}_i-\boldsymbol{\mu}_{m_i}^{(t)}
    \right)
    +
    \boldsymbol{\mu}_{m_{\mathrm{ref}}}^{(t)}.
    \label{eq:spectral_canonicalization}
\end{equation}

This construction aligns the modality centers by design. Treating the
running means as estimates of their population counterparts gives
\begin{equation}
\begin{aligned}
\mathbb{E}\!\left[
\widetilde{\mathbf{z}}_i^{(t)}
\mid m_i=m
\right]
=
\mathbf{R}_m^{\top}
\left(
\mathbb{E}[\mathbf{z}_i\mid m_i=m]
-\boldsymbol{\mu}_m^{(t)}
\right)
+\boldsymbol{\mu}_{m_{\mathrm{ref}}}^{(t)}
\approx
\boldsymbol{\mu}_{m_{\mathrm{ref}}}^{(t)}.
\end{aligned}
\label{eq:canonicalized_mean}
\end{equation}

For two samples $i$ and $j$ from the same modality $m$, the translation
terms cancel, and orthogonality gives
\begin{equation}
\widetilde{\mathbf{z}}_i^{(t)}
-
\widetilde{\mathbf{z}}_j^{(t)}
=
\mathbf{R}_m^\top
(\mathbf{z}_i-\mathbf{z}_j),
\qquad
\left\|
\widetilde{\mathbf{z}}_i^{(t)}
-
\widetilde{\mathbf{z}}_j^{(t)}
\right\|_2
=
\left\|
\mathbf{z}_i-\mathbf{z}_j
\right\|_2.
\label{eq:canonicalized_feature_isometry}
\end{equation}

Equation~\ref{eq:canonicalized_mean} shows that the canonicalized features
of different modalities share the reference-modality mean, whereas
Equation~\ref{eq:canonicalized_feature_isometry} shows that pairwise
distances within each modality remain unchanged. Together, these properties
allow the proposed affine transformation to align first-order modality
statistics without distorting the within-modality metric structure.

\subsubsection{Cross-spectral consistency supervision}

The orthogonality constraint restricts each modality transformation to
preserve feature geometry, but it does not determine which orthogonal
matrix establishes identity-consistent correspondences across spectral
modalities. Indeed, multiple orthogonal matrices can preserve the same
within-modality relationships while inducing substantially different
cross-spectral similarities. We therefore learn the modality-specific
transformations by encouraging canonicalized representations of the same
identity to remain consistent across the observed modality--view
conditions.

Because AS-ReID retrieval is based on angular similarity, we first
$\ell_2$-normalize the canonicalized feature:
$
\mathbf{q}_i^{(t)}
=
\operatorname{norm}\!\left(
\widetilde{\mathbf{z}}_i^{(t)}
\right),
\label{eq:normalized_canonical_feature}
$
where $\operatorname{norm}(\mathbf{a})=\mathbf{a}/\|\mathbf{a}\|_2$ and
$\mathbf{q}_i^{(t)}\in\mathbb{R}^{d}$ is the normalized canonicalized
representation of sample $i$.
Directly minimizing distances between individual cross-spectral samples
can be sensitive to pose, background, and instance-level noise~\citep{wang2020understanding}. We instead
aggregate samples according to their identity, modality, and view before
applying the consistency constraint~\citep{wang2021camera}. For identity $y$, modality $m$, and
view $v$, let
\begin{equation}
    \mathcal{B}_{y,m,v}^{(t)}
    =
    \left\{
        i\in\mathcal{B}^{(t)}
        \;\middle|\;
        y_i=y,\,
        m_i=m,\,
        v_i=v
    \right\}
    \label{eq:ocsfa_cell_subset}
\end{equation}
denote the corresponding subset of the current mini-batch. For every
nonempty subset, we first compute its mean canonicalized representation and
then normalize it to obtain the cell prototype~\citep{snell2017prototypical}:
\begin{equation}
\begin{aligned}
    \overline{\mathbf{q}}_{y,m,v}^{(t)}
    =
    \frac{1}{
        \left|\mathcal{B}_{y,m,v}^{(t)}\right|
    }
    \sum_{i\in\mathcal{B}_{y,m,v}^{(t)}}
    \mathbf{q}_i^{(t)}, \qquad
    \mathbf{p}_{y,m,v}^{(t)}
    =
    \frac{
        \overline{\mathbf{q}}_{y,m,v}^{(t)}
    }{
        \left\|
            \overline{\mathbf{q}}_{y,m,v}^{(t)}
        \right\|_2
    }.
\end{aligned}
\label{eq:ocsfa_cell_prototype}
\end{equation}
Here, $\mathbf{p}_{y,m,v}^{(t)}\in\mathbb{R}^{d}$ summarizes identity $y$
under the modality--view condition $(m,v)$. The view index stratifies the prototypes, whereas
$\mathbf{R}_m$ remains shared across views.

Let
$
    \mathcal{D}_y^{(t)}
    =
    \left\{
        (m,v)\in\mathcal{M}\times\mathcal{V}
        \;\middle|\;
        \left|\mathcal{B}_{y,m,v}^{(t)}\right|>0
    \right\}
    \label{eq:ocsfa_observed_conditions}
$
denote the set of modality--view conditions observed for identity $y$ in
the current mini-batch. We aggregate their prototypes into an
identity-level consensus representation:
\begin{equation}
    \mathbf{p}_y^{(t)}
    =
    \operatorname{norm}\,(
        \frac{1}{
            \left|\mathcal{D}_y^{(t)}\right|
        }
        \sum_{(m,v)\in\mathcal{D}_y^{(t)}}
        \mathbf{p}_{y,m,v}^{(t)}
    ),
    \label{eq:ocsfa_identity_consensus}
\end{equation}
where
$\operatorname{norm}(\mathbf{a})=\mathbf{a}/\|\mathbf{a}\|_2$.
The consensus prototype provides a common identity anchor constructed from
all available conditions rather than privileging a particular
non-reference modality.

Only identities observed under at least two conditions provide a valid
consistency signal. We therefore define
$
    \mathcal{Y}_{+}^{(t)}
    =
    \left\{
        y
        \;\middle|\;
        \left|\mathcal{D}_y^{(t)}\right|\geq 2
    \right\}.
$
The cross-spectral consistency objective minimizes the cosine distance
between each condition-specific prototype and its identity consensus:
\begin{equation}
\mathcal{L}_{\mathrm{OCSFA}}^{(t)}
=
\frac{1}{|\mathcal{Y}_{+}^{(t)}|}
\sum_{y\in\mathcal{Y}_{+}^{(t)}}
\frac{1}{|\mathcal{D}_y^{(t)}|}
\sum_{(m,v)\in\mathcal{D}_y^{(t)}}
\left[
1-
\bigl(\mathbf{p}_{y,m,v}^{(t)}\bigr)^\top
\mathbf{p}_y^{(t)}
\right].
\label{eq:ocsfa_consistency_loss}
\end{equation}
The loss is computed on prototypes obtained by aggregating samples with
the same identity, modality, and view, rather than on individual image
pairs. This aggregation reduces sensitivity to image-specific variations,
such as imperfect cropping, local occlusion, and background changes, and
allows the consistency objective to be applied without explicitly
constructing synchronized cross-spectral pairs~\citep{liu2020parameter}. Combined with the orthogonality constraint, the objective learns modality transformations
that improve identity consistency after spectral canonicalization while
preserving the within-modality feature geometry.

\subsection{Layer-Localized Cross-View Learning}
\label{sec:llcvl}

Unlike spectral variation, the discrepancy between Ground and Aerial views
involves spatial misalignment, scale changes, occlusion, background, and
resolution differences. Such compound variation may be modeled differently
across network depths, making the choice of supervision layer important~\citep{raghu2021vision}.
LLCVL therefore locates the block boundary at which cross-view
representations undergo the most significant transition and applies
cross-view supervision at this boundary. Let
$\mathbf{z}_i^{(\ell)}\in\mathbb{R}^{d_\ell}$ denote the representation of
sample $i$ after block $\ell\in\{1,\ldots,L\}$. The localization statistics
are computed without gradient propagation, whereas the subsequent
cross-view objective directly supervises the selected intermediate
representation.

\subsubsection{Block-wise view-transition localization}

For each block and spectral modality, we characterize the representation by
within-view representation stability and cross-view identity consistency. All statistics are
computed from detached, normalized features
$\overline{\mathbf{z}}_i^{(\ell)}
=\operatorname{norm}(\operatorname{sg}[\mathbf{z}_i^{(\ell)}])$,
$\operatorname{sg}[\cdot]$ denotes stop-gradient.

Let $\mathcal{C}_{y,m,v}$ contain the observations accumulated during an
epoch for identity $y$, modality $m$, and view $v$. Their block-level
prototype is
$
\mathbf{p}_{y,m,v}^{(\ell)}
=
\operatorname{norm} \,(
\frac{1}{|\mathcal{C}_{y,m,v}|}
\sum_{i\in\mathcal{C}_{y,m,v}}
\overline{\mathbf{z}}_i^{(\ell)}
).
\label{eq:llcvl_full_view_prototype}
$
To independently estimate within-view stability, we alternately divide each
cell into two disjoint subsets,
$\mathcal{C}_{y,m,v}
=\mathcal{C}_{y,m,v}^{(1)}
\mathbin{\dot{\cup}}
\mathcal{C}_{y,m,v}^{(2)}$, and construct
$
\mathbf{p}_{y,m,v}^{(\ell,r)}
=
\operatorname{norm}\,(
\frac{1}{|\mathcal{C}_{y,m,v}^{(r)}|}
\sum_{i\in\mathcal{C}_{y,m,v}^{(r)}}
\overline{\mathbf{z}}_i^{(\ell)}
),
 r\in\{1,2\}.
\label{eq:llcvl_split_prototypes}
$
The full prototype is used for cross-view comparison, whereas the split
prototypes are used only to estimate within-view stability.

Let $\mathcal{Y}_m$ contain identities with valid split prototypes in both
Ground and Aerial views under modality $m$. We construct the cross-view
similarity matrix
\begin{equation}
\mathbf{S}_m^{(\ell)}(y,y')
=
\bigl(\mathbf{p}_{y,m,\mathrm{G}}^{(\ell)}\bigr)^\top
\mathbf{p}_{y',m,\mathrm{A}}^{(\ell)},
\qquad y,y'\in\mathcal{Y}_m.
\label{eq:llcvl_cross_view_similarity}
\end{equation}
Its diagonal contains same-identity cross-view similarities, while its
off-diagonal elements compare different identities. We measure cross-view
identity reliability by the bidirectional rank-1 accuracy
\begin{equation}
\begin{aligned}
\kappa_m^{(\ell)}
=
\frac{1}{2|\mathcal{Y}_m|}
\sum_{y\in\mathcal{Y}_m}
\Big[
\mathbb{I}\,(
\mathbf{S}_m^{(\ell)}(y,y)>
\max_{y' \neq y}
\mathbf{S}_m^{(\ell)}(y,y')
)
+\mathbb{I}\,(
\mathbf{S}_m^{(\ell)}(y,y)>
\max_{y' \neq y}
\mathbf{S}_m^{(\ell)}(y',y)
)
\Big].
\end{aligned}
\label{eq:llcvl_identity_reliability}
\end{equation}
The two indicators evaluate Ground-to-Aerial and Aerial-to-Ground
retrieval, respectively.

We quantify the remaining view discrepancy by comparing within-view
stability with same-identity cross-view similarity:
\begin{equation}
\begin{aligned}
s_{\mathrm{same},m}^{(\ell)}
&=
\frac{1}{2|\mathcal{Y}_m|}
\sum_{y\in\mathcal{Y}_m}
\sum_{v\in\{\mathrm{G},\mathrm{A}\}}
\bigl(\mathbf{p}_{y,m,v}^{(\ell,1)}\bigr)^\top
\mathbf{p}_{y,m,v}^{(\ell,2)},\\
s_{\mathrm{cross},m}^{(\ell)}
&=
\frac{1}{|\mathcal{Y}_m|}
\sum_{y\in\mathcal{Y}_m}
\mathbf{S}_m^{(\ell)}(y,y),\qquad
\delta_m^{(\ell)}
=
s_{\mathrm{same},m}^{(\ell)}
-
s_{\mathrm{cross},m}^{(\ell)}.
\end{aligned}
\label{eq:llcvl_view_discrepancy}
\end{equation}
A positive $\delta_m^{(\ell)}$ indicates that same-identity representations
are more consistent within a view than across views. The transition score
between blocks $\ell$ and $\ell+1$ is
\begin{equation}
\tau_m^{(\ell)}
=
\sqrt{\kappa_m^{(\ell)}\kappa_m^{(\ell+1)}}
\begin{cases}
\mathbb{I}[\delta_m^{(\ell)}>0]\,
\mathbb{I}[\delta_m^{(\ell+1)}\leq0],
& \text{if a sign crossing exists},\\
[\delta_m^{(\ell)}-\delta_m^{(\ell+1)}]_+,
& \text{otherwise},
\end{cases}
\label{eq:llcvl_transition_score}
\end{equation}
where $[a]_+=\max(a,0)$. Here, $\tau_m^{(\ell)}$ evaluates the
transition from block $\ell$ to block $\ell+1$: a large value indicates
that the transition is identity-reliable and that the residual view gap
either crosses zero or decreases sharply.

To reduce sensitivity to identity composition, we compute these statistics
over $B$ fixed identity subsets. For each subset $b$, we aggregate
$\kappa_{b,m}^{(\ell)}$ and $\delta_{b,m}^{(\ell)}$ across modalities to
obtain $\overline{\tau}_b^{(\ell)}$. Each subset nominates one boundary, and
the final boundary is selected by voting:
\begin{equation}
\ell_b^\star
=
\operatorname*{arg\,max}_{\ell\in\{1,\ldots,L-1\}}
\overline{\tau}_b^{(\ell)},
\qquad
\ell^\star
=
\operatorname*{arg\,max}_{\ell\in\{1,\ldots,L-1\}}
\sum_{b=1}^{B}\mathbb{I}(\ell_b^\star=\ell).
\label{eq:llcvl_boundary_selection}
\end{equation}
We additionally require modality-specific agreement before applying LLCVL
to $\mathbf{z}_i^{(\ell^\star)}$, the output of block $\ell^\star$.
Partitioning, consensus, and activation details are provided in
Appendix~\ref{app:llcvl_localization}.

\subsubsection{Layer-localized cross-view supervision}

The selected boundary $\ell^\star$ lies between blocks $\ell^\star$ and
$\ell^\star+1$, and cross-view supervision is applied to the output of block
$\ell^\star$. Unlike the detached features used for localization, the
training features retain their gradients. We define
$\mathbf{u}_i^{(t)}
=\operatorname{norm}(\mathbf{z}_i^{(\ell^\star)})$ and let
$\mathcal{B}_{y,m,v}^{(t)}$ contain the samples of identity $y$, modality
$m$, and view $v$ in the current mini-batch. The Ground and Aerial
prototypes are
\begin{equation}
\begin{aligned}
\mathbf{g}_{y,m}^{(t)}
=\operatorname{norm}\,(
\frac{1}{|\mathcal{B}_{y,m,\mathrm{G}}^{(t)}|}
\sum_{i\in\mathcal{B}_{y,m,\mathrm{G}}^{(t)}}
\mathbf{u}_i^{(t)}), \qquad
\mathbf{a}_{y,m}^{(t)}
=\operatorname{norm}\,(
\frac{1}{|\mathcal{B}_{y,m,\mathrm{A}}^{(t)}|}
\sum_{i\in\mathcal{B}_{y,m,\mathrm{A}}^{(t)}}
\mathbf{u}_i^{(t)}).
\end{aligned}
\label{eq:llcvl_batch_prototypes}
\end{equation}
Prototypes are constructed separately within each modality so that the
objective focuses on view variation without mixing spectral discrepancies.

Let $\mathcal{Y}_m^{(t)}$ contain identities for which both prototypes are
available. Using the same identity ordering for both views, we construct
$
\mathbf{C}_m^{(t)}(y,y')
=
\bigl(\mathbf{g}_{y,m}^{(t)}\bigr)^\top
\mathbf{a}_{y',m}^{(t)},
 y,y'\in\mathcal{Y}_m^{(t)}.
\label{eq:llcvl_batch_similarity}
$
The diagonal entries compare the same identity across views, whereas the
off-diagonal entries provide cross-identity negatives~\citep{khosla2020supervised}. We optimize both
retrieval directions using
\begin{equation}
\mathcal{L}_m^{(t)}
=
\frac{1}{2}
\left[
\operatorname{CE}\!\left(
\mathbf{C}_m^{(t)}/T,\operatorname{diag}
\right)
+
\operatorname{CE}\!\left(
(\mathbf{C}_m^{(t)})^\top/T,\operatorname{diag}
\right)
\right],
\label{eq:llcvl_bidirectional_loss}
\end{equation}
where $T$ is the temperature and
$\operatorname{CE}(\cdot,\operatorname{diag})$ denotes row-wise
cross-entropy using the diagonal entry as the positive class. The first
term retrieves Aerial prototypes using Ground queries, while the second
performs the reverse retrieval. An explicit expansion of the $\mathcal{L}_m^{(t)}$ is provided in
Appendix~\ref{app:llcvl_bidirectional_loss}.

Only modalities containing at least two valid identities provide both
positive and negative pairs. Defining
$\mathcal{M}_{\mathrm{act}}^{(t)}
=\{m\in\mathcal{M}\mid|\mathcal{Y}_m^{(t)}|\geq2\}$, the final objective is
\begin{equation}
\mathcal{L}_{\mathrm{LLCVL}}^{(t)}
=
\frac{1}{|\mathcal{M}_{\mathrm{act}}^{(t)}|}
\sum_{m\in\mathcal{M}_{\mathrm{act}}^{(t)}}
\mathcal{L}_m^{(t)}.
\label{eq:llcvl_loss}
\end{equation}
The loss is set to zero if no modality is active. 

\subsection{Overall Training Objective}
\label{sec:overall_objective}

The complete objective is
\begin{equation}
    \mathcal{L}
    =\mathcal{L}_{\mathrm{Base}}(\widetilde{\mathbf{z}})
    +\lambda_{\mathrm{O}}\mathcal{L}_{\mathrm{OCSFA}}
    +\lambda_{\mathrm{L}}\mathcal{L}_{\mathrm{LLCVL}},
    \label{eq:overall_training_objective}
\end{equation}
where $\mathcal{L}_{\mathrm{Base}}$ is the baseline ReID objective, and
$\lambda_{\mathrm{O}}$ and $\lambda_{\mathrm{L}}$ weight the spectral and
view losses. LLCVL is used only during training. At inference, retrieval uses
the final OCSFA-canonicalized embedding and introduces no additional branch.

\section{Experiments}

\begin{table}[t]
  \caption{Comparison under the AS-ReID setting. WHU-MARS-1000
  and WHU-MARS-2337 are trained and evaluated on their respective
  splits. WHU-MARS-1000-GD evaluates the
  WHU-MARS-1000-trained model using ground and daytime queries and
  galleries only. \textbf{Bold} values indicate the best performance. * denotes  our reproduction.}
  \label{tab:as-reid-comparison}
  \centering
  \begingroup
  \setlength{\tabcolsep}{2.4pt}
  \renewcommand{\arraystretch}{1.08}
  \resizebox{\linewidth}{!}{%
    \begin{tabular}{@{}lcccccccccccccc@{}}
      \toprule
      \multirow{2}{*}{Method} & \multirow{2}{*}{Venue} & \multirow{2}{*}{Params}
      & \multicolumn{4}{c}{WHU-MARS-1000-GD}
      & \multicolumn{4}{c}{WHU-MARS-1000}
      & \multicolumn{4}{c}{WHU-MARS-2337} \\
      
      & &
      & mAP & R-1 & R-5 & R-10
      & mAP & R-1 & R-5 & R-10
      & mAP & R-1 & R-5 & R-10 \\
      \midrule
      BoT \citep{luo2019bag}         & CVPRW19 & 23.5M
        & 10.6 & 24.9 & 37.9 & 45.6 & 5.9 & 18.4 & 32.5 & 40.1 & 4.6 & 14.8 & 26.2 & 32.5 \\
      AGW \citep{ye2021deep}         & TPAMI21 & 23.5M
        & 6.1 & 17.0 & 27.8 & 35.9 & 4.0 & 15.6 & 28.7 & 36.0 & 5.2 & 16.9 & 28.7 & 35.1 \\
      MSINet \citep{gu2023msinet}       & CVPR23  & 2.3M
        & 9.7 & 26.9 & 39.5 & 46.3 & 5.6 & 21.1 & 37.5 & 46.0 & 2.6 & 14.8 & 25.4 & 31.6 \\
      TransReID \citep{he2021transreid}    & ICCV21  & 99.9M
        & 9.6 & 18.9 & 34.1 & 43.4 & 7.4 & 17.1 & 30.3 & 38.2 & 5.5 & 13.1 & 23.4 & 29.1 \\
      TransReID-SSL \citep{luo2021self} & ArXiv21 & 88.4M
        & 14.0 & 30.1 & 44.1 & 51.7 & 10.1 & 26.7 & 43.8 & 51.7 & 9.2 & 24.4 & 39.1 & 46.2 \\
      DC-Former \citep{li2023dc}    & AAAI23  & 85.8M
        & 9.9 & 20.1 & 34.9 & 42.0 & 6.5 & 16.3 & 29.9 & 36.7 & 4.3 & 10.9 & 19.8 & 25.5 \\
      CLIP-ReID \citep{li2023clip}    & AAAI23  & 125.3M
        & 13.8 & 28.9 & 42.7 & 49.6 & 10.6 & 26.6 & 42.6 & 50.4 & 9.3 & 24.1 & 37.5 & 44.0 \\
      PHA \citep{zhang2023pha}          & CVPR23  & 107.0M
        & 9.6 & 22.0 & 33.9 & 42.3 & 7.5 & 15.9 & 28.2 & 35.3 & 5.5 & 12.0 & 21.1 & 26.3 \\
      VDT \citep{zhang2024view}          & CVPR24  & 85.8M
        & 13.1 & 31.0 & 44.1 & 51.1 & 7.8 & 25.2 & 41.9 & 50.4 & 6.3 & 20.0 & 33.5 & 40.4 \\
      DTST \citep{wang2024dynamic}         & ArXiv24 & 86.9M
        & 11.6 & 29.8 & 42.5 & 47.9 & 6.8 & 23.4 & 39.8 & 47.9 & 7.5 & 23.5 & 37.9 & 45.3 \\
      SeCap \citep{wang2025secap}        & CVPR25  & 130.9M
        & 13.4 & 28.1 & 41.2 & 47.8 & 10.4 & 26.4 & 42.4 & 50.4 & 8.0 & 21.4 & 34.1 & 41.0 \\
      UAD* \citep{whu-mars} & CVPR26 & 85.7M & 14.4 & 31.8 & 47.1 & 52.6 & 11.0 & 29.3 & 47.1 & 54.6 & 9.5 & 25.9 & 40.9 & 48.2\\
        
      \rowcolor{asreidours}
      OSFAL (Ours) & This paper & 88.7M
        & \textbf{16.0} & \textbf{35.9} & \textbf{50.7} & \textbf{57.9}
        & \textbf{12.3} & \textbf{34.3} & \textbf{51.4} & \textbf{58.8}
        & \textbf{10.4} & \textbf{28.8} & \textbf{43.5} & \textbf{50.8} \\
      \bottomrule
    \end{tabular}%
  }
  \endgroup
\end{table}

\subsection{Experimental Setup}
\label{sec:experimental_setup}

\textbf{Datasets and evaluation metrics.}
We conduct experiments on WHU-MARS~\citep{whu-mars}, which,
to our knowledge, is currently the only benchmark dedicated
to AS-ReID. It provides two versions, WHU-MARS-1000 and
WHU-MARS-2337, for which we follow the official splits
and evaluation protocols. We report CMC accuracies at Rank-1, Rank-5, and Rank-10, along with mean average precision (mAP), as evaluation metrics.

\textbf{Implementation details.}
We adopt UAD, introduced alongside the WHU-MARS benchmark
in the same work~\citep{whu-mars}, as our baseline
with a ViT-B/16 backbone.
RGB serves as the reference modality, with
$\mathbf{R}_{\mathrm{RGB}}=\mathbf{I}_d$.
We set the EMA momentum for modality means to $\rho=0.99$
and the LLCVL contrastive temperature to $T=0.2$. The OCSFA and LLCVL loss weights are set to
$\lambda_{\mathrm{O}}=0.1$ and $\lambda_{\mathrm{L}}=0.05$,
respectively.
All other backbone, data preprocessing, optimization,
and evaluation settings follow the baseline.  All experiments are conducted on four NVIDIA GeForce RTX 4080 SUPER GPUs.

\subsection{Main results}
\paragraph{Comparison with state-of-the-art methods.}
(1) \textbf{AS-ReID.}
Table~\ref{tab:as-reid-comparison} compares OSFAL with existing
ReID methods under the AS-ReID setting. OSFAL achieves the best
performance among the compared methods across all four metrics
in the three evaluated settings.
On WHU-MARS-1000, it reaches 12.3\% mAP and 34.3\% Rank-1,
outperforming UAD by 1.3 and 5.0 percentage points, respectively.
On WHU-MARS-1000-GD and WHU-MARS-2337, OSFAL achieves
35.9\% and 28.8\% Rank-1, improving over UAD by 4.1 and
2.9 percentage points, respectively. These results demonstrate
consistent retrieval improvements under both full-scenario
and Ground-daytime evaluation.
(2) \textbf{AG-ReID.}
Table~\ref{tab:ag-reid-comparison} reports aerial--ground retrieval
results on WHU-MARS-1000. OSFAL achieves the best mAP, Rank-1,
and Rank-10 among the compared methods in both retrieval directions.
Compared with the reproduced UAD baseline, Rank-1 increases
from 32.5\% to 39.4\% for Aerial-to-Ground retrieval and
from 30.3\% to 36.0\% for Ground-to-Aerial retrieval.
The improvements in both mAP and rank-based metrics indicate
that OSFAL benefits aerial--ground matching beyond the
full-scenario evaluation.
(3) \textbf{VI-ReID.}
Table~\ref{tab:vi-reid-comparison} compares OSFAL with the reproduced
UAD baseline in four visible--infrared retrieval directions.
Both methods use their AS-ReID-trained checkpoints without
protocol-specific retraining. OSFAL improves Rank-1 and mINP
in all four directions, while increasing mAP in three.
For RGB-to-NIR and NIR-to-RGB retrieval, mAP rises from
15.96\% and 15.62\% to 17.33\% and 16.96\%, respectively.
For RGB-to-TIR and TIR-to-RGB retrieval, Rank-1 increases
from 6.89\% and 7.73\% to 7.63\% and 8.52\%, respectively.

\begin{table*}[t]
\centering

\begin{minipage}[t]{0.49\textwidth}
\vspace{0pt}
\centering
\caption{AG-ReID comparison on WHU-MARS-1000.
A/G denote Aerial/Ground, respectively.
\textbf{Bold} values indicate the best performance. * denotes our reproduction.}
\label{tab:ag-reid-comparison}

\small
\setlength{\tabcolsep}{4pt}
\renewcommand{\arraystretch}{1.08}
\resizebox{\linewidth}{!}{%
\begin{tabular}{@{}lrrrrrr@{}}
\toprule
\multirow{2}{*}{Method}
& \multicolumn{3}{c}{$\mathrm{A}\rightarrow\mathrm{G}$}
& \multicolumn{3}{c}{$\mathrm{G}\rightarrow\mathrm{A}$} \\
\cmidrule(lr){2-4}\cmidrule(l){5-7}
& mAP & R-1 & R-10 & mAP & R-1 & R-10 \\
\midrule
VDT   & 8.9  & 30.4 & 56.7 & 10.7 & 30.2 & 56.4 \\
DTST  & 7.9  & 30.5 & 56.2 & 9.8  & 28.5 & 57.3 \\
SeCap & 10.1 & 26.4 & 50.4 & 12.0 & 25.3 & 50.7 \\
\midrule
UAD* (Baseline)
& 11.4 & 32.5 & 58.3 & 13.1 & 30.3 & 55.1 \\
OSFAL (Ours)
& \textbf{13.5} & \textbf{39.4} & \textbf{63.6}
& \textbf{15.3} & \textbf{36.0} & \textbf{60.7} \\
\bottomrule
\end{tabular}%
}
\end{minipage}%
\hfill
\begin{minipage}[t]{0.49\textwidth}
\vspace{0pt}
\centering
\caption{Bidirectional VI-ReID comparison on WHU-MARS-1000.
UAD denotes our reproduced baseline. \textbf{Bold} values indicate the best performance. * denotes our reproduction.}
\label{tab:vi-reid-comparison}

\small
\setlength{\tabcolsep}{4pt}
\renewcommand{\arraystretch}{1.08}
\resizebox{\linewidth}{!}{%
\begin{tabular}{@{}lrrrrrr@{}}
\toprule
\multirow{2}{*}{Query $\rightarrow$ Gallery}
& \multicolumn{3}{c}{UAD* (Baseline)}
& \multicolumn{3}{c}{OSFAL (Ours)} \\
\cmidrule(lr){2-4}\cmidrule(l){5-7}
& R-1 & mAP & mINP & R-1 & mAP & mINP \\
\midrule
$\mathrm{RGB}\rightarrow\mathrm{NIR}$
& 26.23 & 15.96 & 2.28
& \textbf{27.17} & \textbf{17.33} & \textbf{2.51} \\
$\mathrm{NIR}\rightarrow\mathrm{RGB}$
& 24.64 & 15.62 & 2.85
& \textbf{25.57} & \textbf{16.96} & \textbf{3.16} \\
\midrule
$\mathrm{RGB}\rightarrow\mathrm{TIR}$
& 6.89 & 5.59 & 1.12
& \textbf{7.63} & \textbf{5.88} & \textbf{1.13} \\
$\mathrm{TIR}\rightarrow\mathrm{RGB}$
& 7.73 & \textbf{5.89} & 1.31
& \textbf{8.52} & 5.86 & \textbf{1.35} \\
\bottomrule
\end{tabular}%
}
\end{minipage}

\end{table*}

\begin{table}[t]
  \caption{Component ablation of OSFAL under the AS-ReID setting.
  OCSFA and LLCVL denote orthogonal cross-spectral feature alignment
  and layer-localized cross-view learning, respectively. \textbf{Bold} values indicate the best performance.
  }
  \label{tab:osfal-ablation}
  \centering
  \begingroup
  \setlength{\tabcolsep}{2.2pt}
  \renewcommand{\arraystretch}{1.08}
  \resizebox{\linewidth}{!}{%
    \begin{tabular}{@{}lcccccccccccccc@{}}
      \toprule
      \multicolumn{1}{c}{\multirow{2}{*}{Variant}}
        & \multicolumn{2}{c}{Components}
        & \multicolumn{4}{c}{WHU-MARS-1000-GD}
        & \multicolumn{4}{c}{WHU-MARS-1000}
        & \multicolumn{4}{c}{WHU-MARS-2337} \\
      \cmidrule(lr){2-3}
      \cmidrule(lr){4-7}
      \cmidrule(lr){8-11}
      \cmidrule(lr){12-15}
        & OCSFA & LLCVL
        & mAP & R-1 & R-5 & R-10
        & mAP & R-1 & R-5 & R-10
        & mAP & R-1 & R-5 & R-10 \\
      \midrule

      UAD (Baseline)
        & \ding{55} & \ding{55}
        & 14.4 & 31.8 & 47.0 & 52.6
        & 11.0 & 29.3 & 47.1 & 54.6
        & 9.5 & 25.9 & 40.9 & 48.2 \\

      UAD + OCSFA
        & $\checkmark$ & \ding{55}
        & 15.8 & 35.7 & 50.0 & 57.5
        & 12.0 & 33.4 & 50.3 & 58.6
        & 10.1 & 28.0 & 42.7 & 50.3 \\

      UAD + LLCVL
        & \ding{55} & $\checkmark$
        & 14.5 & 32.2 & 47.4 & 53.8
        & 11.2 & 30.0 & 46.8 & 55.1
        & 9.8 & 26.5 & 41.6 & 49.1 \\

      UAD + OSFAL
        & $\checkmark$ & $\checkmark$
        & \textbf{16.0} & \textbf{35.9}
        & \textbf{50.7} & \textbf{57.9}
        & \textbf{12.3} & \textbf{34.3}
        & \textbf{51.4} & \textbf{58.8}
        & \textbf{10.4} & \textbf{28.8}
        & \textbf{43.5} & \textbf{50.8} \\

      \bottomrule
    \end{tabular}%
  }
  \endgroup
\end{table}

\textbf{Ablation study.}
Table~\ref{tab:osfal-ablation} evaluates the individual and
combined contributions of OCSFA and LLCVL.
OCSFA independently improves mAP and Rank-1 in all three settings,
whereas LLCVL mainly benefits protocols involving both Ground and
Aerial views. Its limited effect on WHU-MARS-1000-GD is expected,
as this protocol contains only Ground images and involves no
aerial--ground matching.
On WHU-MARS-1000, adding OCSFA increases Rank-1 from
29.3\% to 33.4\%, while LLCVL alone raises it to 30.0\%.
Combining both modules further improves Rank-1 to 34.3\%,
exceeding OCSFA alone by 0.9 percentage points.
The combined model also achieves the best results on
WHU-MARS-1000-GD and WHU-MARS-2337, supporting the
complementary benefits of modality-specific spectral alignment
and layer-localized cross-view supervision.



\setlength{\intextsep}{2pt}
\begin{wrapfigure}[23]{r}{0.45\textwidth}
\centering

\begingroup
\captionof{table}{Rank-1 for Ground-to-Ground retrieval
on WHU-MARS-1000.}
\label{tab:ocsfa_inference_decomposition}

\small
\setlength{\tabcolsep}{4pt}
\renewcommand{\arraystretch}{1.08}
\resizebox{\linewidth}{!}{%
\begin{tabular}{@{}lrrr@{}}
\toprule
Query $\rightarrow$ Gallery
& \shortstack{Before\\alignment}
& \shortstack{Mean\\alignment}
& \shortstack{Full\\OCSFA} \\
\midrule
$\mathrm{RGB}\rightarrow\mathrm{NIR}$
& 26.36 & 26.82 & 28.08 \\
$\mathrm{NIR}\rightarrow\mathrm{RGB}$
& 23.77 & 24.83 & 25.30 \\
$\mathrm{RGB}\rightarrow\mathrm{TIR}$
& 6.16 & 6.56 & 7.95 \\
$\mathrm{TIR}\rightarrow\mathrm{RGB}$
& 4.83 & 6.62 & 9.34 \\
$\mathrm{NIR}\rightarrow\mathrm{TIR}$
& 4.17 & 4.70 & 6.75 \\
$\mathrm{TIR}\rightarrow\mathrm{NIR}$
& 4.64 & 6.36 & 7.62 \\
\bottomrule
\end{tabular}%
}
\par
\endgroup

\vspace{6pt}

\includegraphics[width=\linewidth]{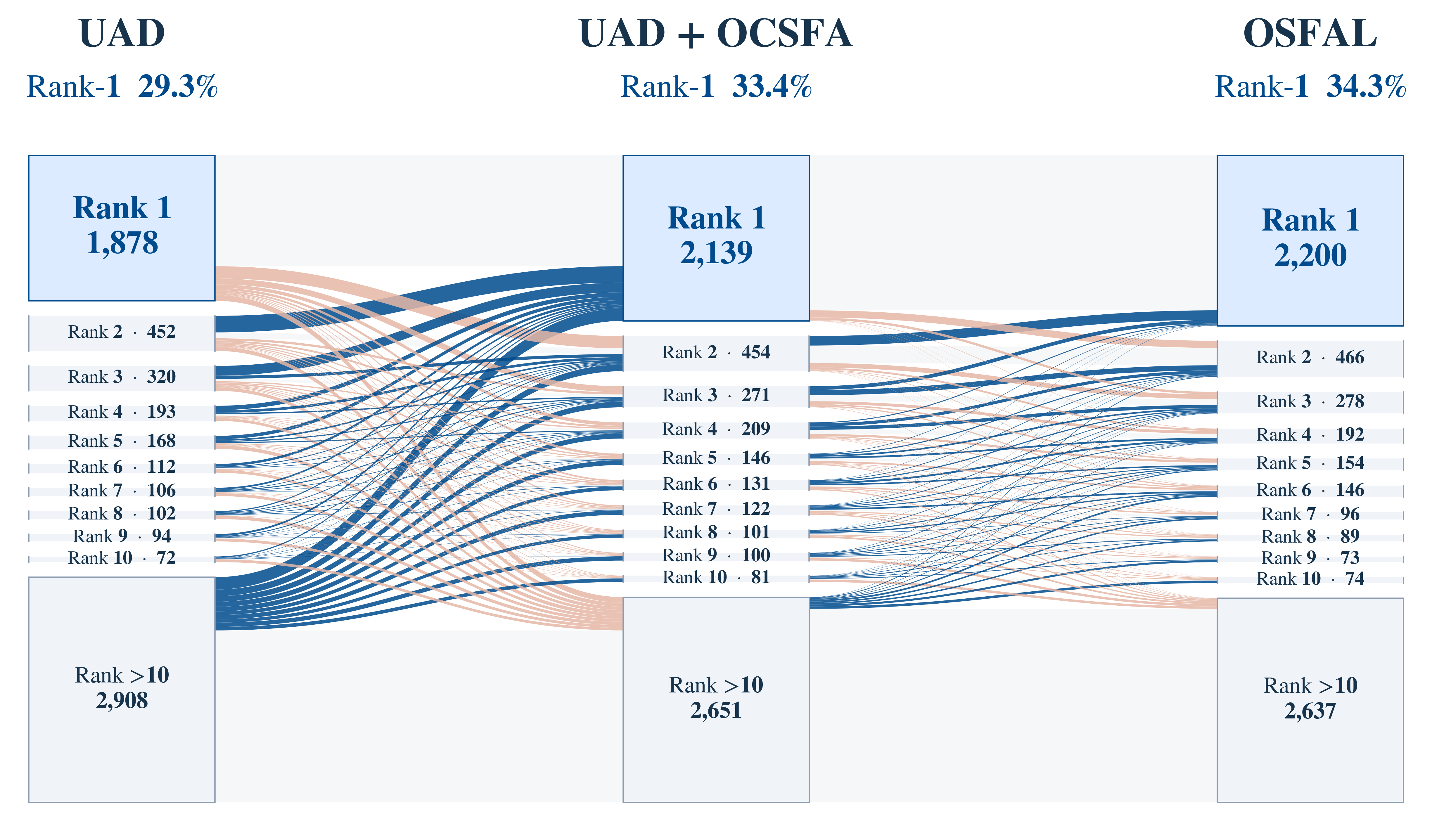}
\caption{Changes in query retrieval ranks after adding OCSFA
and LLCVL to the baseline on WHU-MARS-1000.}
\label{fig:rank_migration}
\end{wrapfigure}


As shown in Table~\ref{tab:ocsfa_inference_decomposition}, we further isolate the
effect of OCSFA under Ground-to-Ground retrieval and progressively
decompose its transformation. Mean alignment improves Rank-1 across all
spectral pairs, indicating the importance of correcting modality-dependent
translations. Full OCSFA consistently yields further gains, confirming that
mean translation and orthogonal rotation are complementary.

Appendix~\ref{app:additional_results} presents sensitivity and transformation-matrix analyses, and additional experimental results.

\subsection{Visualizations}


Figure~\ref{fig:rank_migration} shows the rank changes of individual
queries after introducing OCSFA and LLCVL. OCSFA increases the number
of Rank-1 queries from 1,878 to 2,139, while LLCVL further raises it
to 2,200, yielding a Rank-1 accuracy of 34.3\%. Dark blue and light
orange flows indicate movements toward better and worse ranks,
respectively.

To understand LLCVL's additional gain, we examine the block-wise
representation dynamics in Figure~\ref{fig:overview}(b-i). Early blocks
strengthen identity-discriminative features but may enlarge
the Ground--Aerial discrepancy; once identity representations stabilize,
deeper blocks begin to reduce the view gap. This pattern underscores the
greater difficulty of learning view-invariant representations, consistent
with our discussion in Sec.~\ref{sec:introduction}. The transition score
identifies the boundary where this shift occurs while identity matching
remains reliable.

Appendix~\ref{app:additional_results} presents qualitative retrieval, feature distance density distributions, and additional experimental visualizations.

\section{Conclusion}


We presented OSFAL for AS-ReID, combining orthogonal spectral alignment
with layer-localized cross-view learning. OCSFA centers modality features by means, applies orthogonal rotations,
and translates them into a shared reference space while preserving the within-modality
geometry. LLCVL uses block-wise statistics to locate a key boundary and applies cross-view contrastive supervision at the selected block
output to strengthen identity matching between Ground and Aerial views. Experiments on WHU-MARS demonstrate
consistent improvements across multiple protocols.

\clearpage

\subsection*{AI use statement}

In this work, we used generative AI tools to assist with translation.

We have not used generative AI tools to help develop theoretical models or conceptual frameworks, formulate mathematical claims, provide critical ingredients for proving mathematical claims, assist in the writing of proofs, propose or refine hypotheses, design or provide feedback on research  methodology or experiments, implement methods, support qualitative and thematic data analysis, interpret results.

Generating synthetic data sets, cleaning and reformatting dataset are not applicable to this work.

Additionally, we used generative AI tools to edit a research paper to improve readability. 

We have reviewed all AI-assisted work. We reviewed and revised all AI-assisted text to ensure technical accuracy and consistency with the conducted research. 

We take responsibility for the final content of this work, including text, claims or artifacts produced with the aid of generative AI.

\subsection*{Reproducibility statement}

Our experiments are designed to be fully reproducible. The experimental
setup, evaluation protocols, implementation details, and hyperparameter
settings are described in the main paper and appendix. We will release the complete source code, configuration files,
and model checkpoints corresponding to the reported experimental results
with the camera-ready version.

\bibliography{iclr2027_conference}
\bibliographystyle{iclr2027_conference}

\appendix

\section{Related work}
\label{app:related_work}

\subsection{Any-scenario person re-identification}
Person re-identification~\citep{lin2019improving,ye2021deep,leng2019survey,ming2022deep,ning2024occluded,shu2021large,zhao2025ccup,liu2025try} has been extended beyond conventional RGB
camera networks to accommodate heterogeneous sensing conditions.
Visible--infrared benchmarks, such as SYSU-MM01~\citep{wu2017rgb} and LLCM~\citep{zhang2023diverse}, emphasize
spectral discrepancies and illumination changes,
whereas aerial--ground benchmarks, including CARGO~\citep{zhang2024view} and LAGPeR~\citep{wang2025secap}, emphasize
viewpoint differences between fixed cameras and aerial
platforms.
WHU-MARS brings these challenges together by providing RGB, NIR,
and TIR observations from both Ground and Aerial views.
The associated AS-ReID task requires a single model to retrieve
identities from a heterogeneous gallery spanning all available
modality--view conditions~\citep{whu-mars}.

\subsection{Cross-spectral feature alignment}
Cross-spectral ReID~\citep{zhang2022fmcnet,choi2020hi,ren2024implicit,park2021learning,liang2025m,zhao2026dual} seeks representations that bridge sensor-dependent
appearance differences while retaining identity information. Existing
approaches explore pixel-level alignment, local correspondence learning,
feature augmentation, and knowledge transfer. AlignGAN jointly aligns
images and features through adversarial learning to reduce cross-modality
discrepancies~\citep{wang2019rgb}. Learning by Aligning (LbA) exploits dense
cross-modal correspondences to associate local features and alleviate
spatial misalignment~\citep{park2021learning}. Feature augmentation offers
another route: PartMix mixes part descriptors within and across modalities
for contrastive learning~\citep{kim2023partmix}, while DEEN generates diverse
embeddings to enrich cross-modality feature learning~\citep{zhang2023diverse}.
At the representation level, MCLNet combines modality confusion with
identity-aware center aggregation to encourage modality-invariant and
identity-discriminative features~\citep{hao2021cross}. IDKL further
emphasizes the identity information contained in modality-specific features,
purifying these features and distilling their discriminative knowledge
into modality-shared representations~\citep{ren2024implicit}.
Under unsupervised settings, Multi-Memory Matching (MMM) represents
pseudo-identities with multiple memories and introduces soft cluster-level
alignment to account for intra-class variation and noisy cross-modality
correspondences~\citep{shi2024multi}. More recently, Mapping and
Collaborative Learning (MCL) addresses cross-modality identity mismatches
in unpaired training data through feature mapping and collaborative
alignment at the cluster and instance levels~\citep{yao2025unsupervised}.
Together, these studies highlight the need to reduce spectral discrepancies
while preserving discriminative identity information and establishing
reliable cross-modality correspondences.

OCSFA approaches this trade-off through a geometric constraint on the
alignment map. Orthogonal transformations have also been explored in
model adaptation: OFT preserves pairwise angular relationships between
neuron weights, and BOFT introduces a butterfly parameterization for
efficient orthogonal finetuning~\citep{qiu2023controlling,liu2024parameter}.
Unlike these weight-space adaptation methods, OCSFA learns
modality-specific transformations of image embeddings into a reference
coordinate system. Orthogonal rotations are combined with mean
translation, preserving within-modality Euclidean distances before
normalization. The transformations are learned jointly with the encoder
through identity-wise consistency among modality--view prototypes,
without requiring explicit image-level spectral pairing in the loss.

\subsection{Cross-view feature alignment}
Aerial--ground ReID~\citep{nguyen2024ag,wang2024dynamic,wang2025secap,wang2026sd,zheng2026semantic,li2026gsalign} requires matching identities despite changes in
body orientation, visible regions, scale, and occlusion. Existing
approaches address these challenges through attribute-guided learning,
view-aware architectures, and geometric alignment. The three-stream
network accompanying AG-ReID.v2 combines attribute-guided attention
with head-region features to strengthen identity representations
under elevated viewpoints~\citep{nguyen2024ag}.
VDT separates view-related and view-unrelated features using
hierarchical subtractive separation and an orthogonal
loss~\citep{zhang2024view}. Its orthogonality constraint concerns the
relationship between feature components, rather than an isometric
transformation of embeddings. DTST selects informative tokens to
strengthen identity representations~\citep{wang2024dynamic}, while
SeCap combines input-adaptive prompt recalibration with local feature
refinement~\citep{wang2025secap}. Beyond architectural design,
VIF-AGReID combines patch-level rotational augmentation with a
view-invariant angular loss to reduce sensitivity to viewpoint
changes~\citep{khalid2025bridging}. To address spatial misalignment
more explicitly, GSAlign uses learnable thin-plate-spline transformations
to warp pedestrian features and visibility-aware masks to emphasize
observable body regions~\citep{li2026gsalign}.
More recently, ViSA uses view-aware experts to generate semantic
queries and graph reasoning to align local regions across
views~\citep{zhang2026view}. SD-ReID explores a generative alternative,
using identity- and view-conditioned Stable Diffusion to model
features across viewpoints and combining these features with person
representations for retrieval~\citep{wang2026sd}.

Complementary to architectural design, the depth at which alignment
supervision is introduced also merits consideration. In visible--infrared
ReID, SDCL exploits complementary shallow and deep features through
collaborative contrastive learning~\citep{yang2024shallow}.
LLCVL instead examines block-wise identity matching reliability and
within-view versus cross-view similarities to locate a boundary for
aerial--ground supervision. It applies bidirectional cross-view
contrastive learning at the selected block output within each spectral
modality. The distinction lies in selecting the supervision location
from representation statistics, without introducing an additional
inference branch.

\section{Detailed algebraic properties of orthogonal transformations}
\label{app:orthogonal_derivations}

This appendix provides detailed derivations of the isometric properties of
orthogonal transformations and the Cayley parameterization used to construct
the full-dimensional orthogonal maps in our method.

\subsection{Orthogonal Transformations Are Isometries}
\label{app:orthogonal_isometry}

Let $\mathbf{R}\in\mathbb{R}^{d\times d}$ be an orthogonal matrix satisfying
\begin{equation}
\mathbf{R}^{\top}\mathbf{R}=\mathbf{I}_d.
\label{eq:app_orthogonal_definition}
\end{equation}
Since $\mathbf{R}$ is square, Equation~\ref{eq:app_orthogonal_definition}
implies that $\mathbf{R}^{\top}$ is its inverse:
\begin{equation}
\mathbf{R}^{-1}=\mathbf{R}^{\top}.
\label{eq:app_orthogonal_inverse}
\end{equation}

We next show that applying $\mathbf{R}$ preserves the geometric relations
between feature vectors.

\paragraph{Norm preservation.}
For any $\mathbf{z}_i\in\mathbb{R}^{d}$, the squared norm of its transformed
representation is
\begin{align}
\left\|\mathbf{R}\mathbf{z}_i\right\|_2^2
&=
(\mathbf{R}\mathbf{z}_i)^{\top}
(\mathbf{R}\mathbf{z}_i)
\nonumber\\
&=
\mathbf{z}_i^{\top}
\mathbf{R}^{\top}\mathbf{R}
\mathbf{z}_i
\nonumber\\
&=
\mathbf{z}_i^{\top}\mathbf{I}_d\mathbf{z}_i
\nonumber\\
&=
\mathbf{z}_i^{\top}\mathbf{z}_i
\nonumber\\
&=
\left\|\mathbf{z}_i\right\|_2^2.
\label{eq:app_norm_preservation}
\end{align}
Both sides are nonnegative, so taking their square roots gives
\begin{equation}
\left\|\mathbf{R}\mathbf{z}_i\right\|_2
=
\left\|\mathbf{z}_i\right\|_2.
\label{eq:app_norm_preservation_final}
\end{equation}

\paragraph{Inner-product preservation.}
For any two vectors
$\mathbf{z}_i,\mathbf{z}_j\in\mathbb{R}^{d}$, we have
\begin{align}
(\mathbf{R}\mathbf{z}_i)^{\top}
(\mathbf{R}\mathbf{z}_j)
&=
\mathbf{z}_i^{\top}
\mathbf{R}^{\top}\mathbf{R}
\mathbf{z}_j
\nonumber\\
&=
\mathbf{z}_i^{\top}\mathbf{I}_d\mathbf{z}_j
\nonumber\\
&=
\mathbf{z}_i^{\top}\mathbf{z}_j.
\label{eq:app_inner_product_preservation}
\end{align}

\paragraph{Euclidean-distance preservation.}
The difference between two transformed vectors can be written as
\begin{equation}
\mathbf{R}\mathbf{z}_i-\mathbf{R}\mathbf{z}_j
=
\mathbf{R}(\mathbf{z}_i-\mathbf{z}_j).
\label{eq:app_transformed_difference}
\end{equation}
Using Equation~\ref{eq:app_norm_preservation_final}, its Euclidean distance
is therefore
\begin{align}
\left\|
\mathbf{R}\mathbf{z}_i-\mathbf{R}\mathbf{z}_j
\right\|_2
&=
\left\|
\mathbf{R}(\mathbf{z}_i-\mathbf{z}_j)
\right\|_2
\nonumber\\
&=
\left\|
\mathbf{z}_i-\mathbf{z}_j
\right\|_2.
\label{eq:app_distance_preservation}
\end{align}

\paragraph{Cosine-similarity preservation.}
For nonzero vectors $\mathbf{z}_i$ and $\mathbf{z}_j$, their cosine
similarity after transformation is
\begin{align}
\operatorname{sim}_{\cos}
(\mathbf{R}\mathbf{z}_i,\mathbf{R}\mathbf{z}_j)
&=
\frac{
(\mathbf{R}\mathbf{z}_i)^{\top}
(\mathbf{R}\mathbf{z}_j)
}{
\|\mathbf{R}\mathbf{z}_i\|_2
\|\mathbf{R}\mathbf{z}_j\|_2
}
\nonumber\\
&=
\frac{
\mathbf{z}_i^{\top}\mathbf{z}_j
}{
\|\mathbf{z}_i\|_2
\|\mathbf{z}_j\|_2
}
\nonumber\\
&=
\operatorname{sim}_{\cos}
(\mathbf{z}_i,\mathbf{z}_j),
\label{eq:app_cosine_preservation}
\end{align}
where the second equality follows from
Equations~\ref{eq:app_norm_preservation_final}
and~\ref{eq:app_inner_product_preservation}.

Equations~\ref{eq:app_distance_preservation}
and~\ref{eq:app_cosine_preservation} show that an orthogonal transformation
preserves both Euclidean-distance and cosine-similarity rankings when the
same transformation is applied to all features in a domain. It therefore
changes the coordinate orientation without scaling, shearing, or collapsing
the original feature geometry.

\subsection{Full-dimensional orthogonal maps via the cayley transform}
\label{app:cayley_derivation}

\paragraph{Construction of a skew-symmetric generator.}
The implementation begins with an unconstrained trainable matrix
$\mathbf{W}\in\mathbb{R}^{d\times d}$. We construct
\begin{equation}
\mathbf{A}
=
\frac{1}{2}
\left(\mathbf{W}-\mathbf{W}^{\top}\right).
\label{eq:app_skew_construction}
\end{equation}
Taking its transpose gives
\begin{align}
\mathbf{A}^{\top}
&=
\frac{1}{2}
\left(\mathbf{W}-\mathbf{W}^{\top}\right)^{\top}
\nonumber\\
&=
\frac{1}{2}
\left(\mathbf{W}^{\top}-\mathbf{W}\right)
\nonumber\\
&=
-\frac{1}{2}
\left(\mathbf{W}-\mathbf{W}^{\top}\right)
\nonumber\\
&=
-\mathbf{A}.
\label{eq:app_skew_proof}
\end{align}
Thus, $\mathbf{A}$ is skew-symmetric for any value of the unconstrained
parameter $\mathbf{W}$.

\paragraph{Invertibility of $\mathbf{I}_d+\mathbf{A}$.}
The Cayley transform requires $\mathbf{I}_d+\mathbf{A}$ to be invertible.
Suppose that a vector $\mathbf{u}\in\mathbb{R}^{d}$ satisfies
\begin{equation}
(\mathbf{I}_d+\mathbf{A})\mathbf{u}=\mathbf{0}.
\label{eq:app_cayley_null_assumption}
\end{equation}
Multiplying from the left by $\mathbf{u}^{\top}$ yields
\begin{align}
0
&=
\mathbf{u}^{\top}
(\mathbf{I}_d+\mathbf{A})
\mathbf{u}
\nonumber\\
&=
\mathbf{u}^{\top}\mathbf{u}
+
\mathbf{u}^{\top}\mathbf{A}\mathbf{u}
\nonumber\\
&=
\|\mathbf{u}\|_2^2
+
\mathbf{u}^{\top}\mathbf{A}\mathbf{u}.
\label{eq:app_cayley_null_product}
\end{align}
The scalar $\mathbf{u}^{\top}\mathbf{A}\mathbf{u}$ satisfies
\begin{align}
\mathbf{u}^{\top}\mathbf{A}\mathbf{u}
&=
\left(
\mathbf{u}^{\top}\mathbf{A}\mathbf{u}
\right)^{\top}
\nonumber\\
&=
\mathbf{u}^{\top}\mathbf{A}^{\top}\mathbf{u}
\nonumber\\
&=
-\mathbf{u}^{\top}\mathbf{A}\mathbf{u}.
\label{eq:app_skew_quadratic}
\end{align}
It must therefore be zero. Substituting this result into
Equation~\ref{eq:app_cayley_null_product} gives
\begin{equation}
\|\mathbf{u}\|_2^2=0,
\end{equation}
which implies $\mathbf{u}=\mathbf{0}$. Hence,
$\mathbf{I}_d+\mathbf{A}$ has a trivial null space and is invertible.
Applying the same argument to $-\mathbf{A}$ shows that
$\mathbf{I}_d-\mathbf{A}$ is also invertible.

\paragraph{Cayley construction.}
We define the orthogonal transformation as
\begin{equation}
\mathbf{R}
=
\operatorname{Cay}(\mathbf{A})
=
(\mathbf{I}_d+\mathbf{A})^{-1}
(\mathbf{I}_d-\mathbf{A}).
\label{eq:app_cayley_definition}
\end{equation}
For compactness, let
\begin{equation}
\mathbf{P}=\mathbf{I}_d+\mathbf{A},
\qquad
\mathbf{N}=\mathbf{I}_d-\mathbf{A}.
\label{eq:app_cayley_auxiliary}
\end{equation}
Both matrices are polynomials in $\mathbf{A}$, and therefore commute:
\begin{align}
\mathbf{P}\mathbf{N}
&=
(\mathbf{I}_d+\mathbf{A})
(\mathbf{I}_d-\mathbf{A})
\nonumber\\
&=
\mathbf{I}_d-\mathbf{A}^2
\nonumber\\
&=
(\mathbf{I}_d-\mathbf{A})
(\mathbf{I}_d+\mathbf{A})
\nonumber\\
&=
\mathbf{N}\mathbf{P}.
\label{eq:app_cayley_commutation}
\end{align}
Consequently, their inverses also commute with
$\mathbf{P}$ and $\mathbf{N}$.

Using $\mathbf{A}^{\top}=-\mathbf{A}$, we obtain
\begin{equation}
\mathbf{P}^{\top}=\mathbf{N},
\qquad
\mathbf{N}^{\top}=\mathbf{P}.
\label{eq:app_cayley_transposes}
\end{equation}
Taking the transpose of Equation~\ref{eq:app_cayley_definition} gives
\begin{align}
\mathbf{R}^{\top}
&=
\left(\mathbf{P}^{-1}\mathbf{N}\right)^{\top}
\nonumber\\
&=
\mathbf{N}^{\top}
\left(\mathbf{P}^{-1}\right)^{\top}
\nonumber\\
&=
\mathbf{P}
\left(\mathbf{P}^{\top}\right)^{-1}
\nonumber\\
&=
\mathbf{P}\mathbf{N}^{-1}.
\label{eq:app_cayley_transpose}
\end{align}
Therefore,
\begin{align}
\mathbf{R}^{\top}\mathbf{R}
&=
\left(\mathbf{P}\mathbf{N}^{-1}\right)
\left(\mathbf{P}^{-1}\mathbf{N}\right)
\nonumber\\
&=
\mathbf{P}\mathbf{P}^{-1}
\mathbf{N}^{-1}\mathbf{N}
\nonumber\\
&=
\mathbf{I}_d.
\label{eq:app_cayley_orthogonality}
\end{align}
The reordering in the second line is valid because the matrices commute,
as established in Equation~\ref{eq:app_cayley_commutation}. Hence, the
Cayley transform produces an exactly orthogonal matrix in exact arithmetic.

\paragraph{Full-rank property.}
Suppose that $\mathbf{R}\mathbf{u}=\mathbf{0}$. Multiplying by
$\mathbf{R}^{\top}$ gives
\begin{align}
\mathbf{u}
&=
\mathbf{I}_d\mathbf{u}
\nonumber\\
&=
\mathbf{R}^{\top}\mathbf{R}\mathbf{u}
\nonumber\\
&=
\mathbf{R}^{\top}\mathbf{0}
\nonumber\\
&=
\mathbf{0}.
\end{align}
Thus, $\mathbf{R}$ has a trivial null space. Since
$\mathbf{R}\in\mathbb{R}^{d\times d}$ is square,
\begin{equation}
\operatorname{rank}(\mathbf{R})=d.
\label{eq:app_cayley_full_rank}
\end{equation}
Notice that this conclusion concerns the rank of $\mathbf{R}$; the
skew-symmetric generator $\mathbf{A}$ itself need not be full rank.

A $d\times d$ skew-symmetric matrix has zero diagonal entries. Each entry
above the diagonal uniquely determines the corresponding entry below the
diagonal:
\begin{equation}
A_{ji}=-A_{ij}.
\end{equation}
There are
\begin{equation}
\frac{d(d-1)}{2}
\end{equation}
entries above the diagonal. The dense Cayley parameterization therefore
provides $d(d-1)/2$ effective degrees of freedom and does not impose a
predefined low-rank factorization on the resulting orthogonal map.

\paragraph{Identity initialization.}
When the unconstrained parameter is initialized as
$\mathbf{W}=\mathbf{0}$, Equation~\ref{eq:app_skew_construction} gives
$\mathbf{A}=\mathbf{0}$. Equation~\ref{eq:app_cayley_definition} then gives
\begin{align}
\mathbf{R}
&=
(\mathbf{I}_d+\mathbf{0})^{-1}
(\mathbf{I}_d-\mathbf{0})
\nonumber\\
&=
\mathbf{I}_d^{-1}\mathbf{I}_d
\nonumber\\
&=
\mathbf{I}_d.
\label{eq:app_cayley_identity}
\end{align}
The transformation therefore begins as an identity map and is optimized
continuously with the rest of the network.

\subsection{Scope of the cayley parameterization}
\label{app:cayley_scope}

The Cayley transform does not represent orthogonal matrices with eigenvalue
$-1$. To see this, adding $\mathbf{I}_d$ to
Equation~\ref{eq:app_cayley_definition} gives
\begin{align}
\mathbf{I}_d+\mathbf{R}
&=
\mathbf{I}_d+
(\mathbf{I}_d+\mathbf{A})^{-1}
(\mathbf{I}_d-\mathbf{A})
\nonumber\\
&=
(\mathbf{I}_d+\mathbf{A})^{-1}
\left[
(\mathbf{I}_d+\mathbf{A})
+
(\mathbf{I}_d-\mathbf{A})
\right]
\nonumber\\
&=
2(\mathbf{I}_d+\mathbf{A})^{-1}.
\label{eq:app_cayley_no_minus_one}
\end{align}
The right-hand side is invertible, so $\mathbf{I}_d+\mathbf{R}$ is
invertible. Therefore, no nonzero vector $\mathbf{u}$ can satisfy
$\mathbf{R}\mathbf{u}=-\mathbf{u}$, and $-1$ cannot be an eigenvalue of
$\mathbf{R}$.

Conversely, let $\mathbf{R}$ be an orthogonal matrix for which
$\mathbf{I}_d+\mathbf{R}$ is invertible. Define
\begin{equation}
\mathbf{A}
=
(\mathbf{I}_d-\mathbf{R})
(\mathbf{I}_d+\mathbf{R})^{-1}.
\label{eq:app_inverse_cayley}
\end{equation}
Taking the transpose yields
\begin{align}
\mathbf{A}^{\top}
&=
(\mathbf{I}_d+\mathbf{R}^{\top})^{-1}
(\mathbf{I}_d-\mathbf{R}^{\top}).
\label{eq:app_inverse_cayley_transpose}
\end{align}
Since $\mathbf{R}^{\top}=\mathbf{R}^{-1}$, we have
\begin{align}
\mathbf{I}_d+\mathbf{R}^{\top}
&=
\mathbf{R}^{\top}(\mathbf{I}_d+\mathbf{R}),\\
\mathbf{I}_d-\mathbf{R}^{\top}
&=
\mathbf{R}^{\top}(\mathbf{R}-\mathbf{I}_d).
\end{align}
Substituting these identities into
Equation~\ref{eq:app_inverse_cayley_transpose} gives
\begin{align}
\mathbf{A}^{\top}
&=
\left[
\mathbf{R}^{\top}(\mathbf{I}_d+\mathbf{R})
\right]^{-1}
\mathbf{R}^{\top}(\mathbf{R}-\mathbf{I}_d)
\nonumber\\
&=
(\mathbf{I}_d+\mathbf{R})^{-1}
\mathbf{R}\mathbf{R}^{\top}
(\mathbf{R}-\mathbf{I}_d)
\nonumber\\
&=
(\mathbf{I}_d+\mathbf{R})^{-1}
(\mathbf{R}-\mathbf{I}_d)
\nonumber\\
&=
-(\mathbf{I}_d-\mathbf{R})
(\mathbf{I}_d+\mathbf{R})^{-1}
\nonumber\\
&=
-\mathbf{A}.
\label{eq:app_inverse_cayley_skew}
\end{align}
Thus, the inverse Cayley transform produces a skew-symmetric matrix.

Finally,
\begin{align}
\mathbf{I}_d+\mathbf{A}
&=
2(\mathbf{I}_d+\mathbf{R})^{-1},\\
\mathbf{I}_d-\mathbf{A}
&=
2\mathbf{R}(\mathbf{I}_d+\mathbf{R})^{-1}.
\end{align}
Substituting them into the Cayley transform gives
\begin{align}
\operatorname{Cay}(\mathbf{A})
&=
(\mathbf{I}_d+\mathbf{A})^{-1}
(\mathbf{I}_d-\mathbf{A})
\nonumber\\
&=
\left[
2(\mathbf{I}_d+\mathbf{R})^{-1}
\right]^{-1}
\left[
2\mathbf{R}(\mathbf{I}_d+\mathbf{R})^{-1}
\right]
\nonumber\\
&=
(\mathbf{I}_d+\mathbf{R})
\mathbf{R}
(\mathbf{I}_d+\mathbf{R})^{-1}
\nonumber\\
&=
\mathbf{R},
\end{align}
where the last equality follows because $\mathbf{R}$ commutes with
$\mathbf{I}_d+\mathbf{R}$. The Cayley transform therefore parameterizes
precisely the orthogonal matrices without eigenvalue $-1$, while always
producing a full-rank orthogonal map.

\section{Additional Details of LLCVL Localization}
\label{app:llcvl_localization}

\paragraph{Epoch-wise accumulation and split construction.}
At the beginning of each epoch, we initialize an empty feature-statistics
bank for every block and identity--modality--view cell. Suppose the samples
of a cell $\mathcal{C}_{y,m,v}$ are observed in the order
$i_1,i_2,\ldots,i_N$. We assign them alternately to two disjoint subsets:
\begin{equation}
\begin{aligned}
\mathcal{C}_{y,m,v}^{(1)}
&=
\left\{i_j\in\mathcal{C}_{y,m,v}\mid j\ \text{is odd}\right\},\\
\mathcal{C}_{y,m,v}^{(2)}
&=
\left\{i_j\in\mathcal{C}_{y,m,v}\mid j\ \text{is even}\right\}.
\end{aligned}
\label{eq:app_llcvl_alternating_split}
\end{equation}
This deterministic interleaving prevents either subset from being formed
exclusively from an early or late portion of the epoch.

For each block $\ell$ and split $r\in\{1,2\}$, we accumulate the sufficient
statistics
\begin{equation}
\mathbf{a}_{y,m,v,r}^{(\ell)}
=
\sum_{i\in\mathcal{C}_{y,m,v}^{(r)}}
\overline{\mathbf{z}}_i^{(\ell)},
\qquad
n_{y,m,v,r}
=
\left|\mathcal{C}_{y,m,v}^{(r)}\right|.
\label{eq:app_llcvl_sufficient_statistics}
\end{equation}
In distributed training, these sums and counts are aggregated across all
workers at the end of the epoch. The full-view prototype used for cross-view
comparison is computed from all observations in the cell:
\begin{equation}
\mathbf{p}_{y,m,v}^{(\ell)}
=
\operatorname{norm}\!\left(
\frac{
\mathbf{a}_{y,m,v,1}^{(\ell)}
+
\mathbf{a}_{y,m,v,2}^{(\ell)}
}{
n_{y,m,v,1}+n_{y,m,v,2}
}
\right).
\label{eq:app_llcvl_full_prototype}
\end{equation}
By contrast, the two split prototypes used to estimate within-view
stability are
\begin{equation}
\mathbf{p}_{y,m,v}^{(\ell,r)}
=
\operatorname{norm}\!\left(
\frac{\mathbf{a}_{y,m,v,r}^{(\ell)}}
{n_{y,m,v,r}}
\right),
\qquad r\in\{1,2\}.
\label{eq:app_llcvl_split_prototype}
\end{equation}
Thus, Equation~\ref{eq:app_llcvl_full_prototype} is a sample-count-weighted
estimate based on the complete cell and is not obtained by averaging the
two normalized split prototypes. The split is introduced solely to provide
two independent estimates of the same view condition.

\paragraph{Identity-partition voting.}
To reduce the sensitivity of the selected boundary to a particular set of
identities, we evaluate the transition statistics over multiple fixed
identity partitions. For each random seed
$\xi\in\{1234,42,2026\}$, the training identities are randomly permuted and
divided into $K=5$ disjoint folds. Let
$\mathcal{F}_{\xi,k}$ denote fold $k$ under seed $\xi$. For modality $m$,
only identities having nonempty split subsets under both views are retained:
\begin{equation}
\mathcal{Y}_{\xi,k,m}
=
\left\{
y\in\mathcal{F}_{\xi,k}
\;\middle|\;
n_{y,m,v,r}>0,\ 
\forall v\in\{\mathrm{G},\mathrm{A}\},
\ \forall r\in\{1,2\}
\right\}.
\label{eq:app_llcvl_valid_identities}
\end{equation}
A fold--modality combination is considered valid when
$|\mathcal{Y}_{\xi,k,m}|\geq2$. We compute
$\kappa_{m,\xi,k}^{(\ell)}$, $\delta_{m,\xi,k}^{(\ell)}$, and
$\tau_{m,\xi,k}^{(\ell)}$ using only these identities. It then casts a vote
for the boundary
\begin{equation}
b_{\xi,k,m}
=
\underset{\ell\in\{1,\ldots,L-1\}}{\arg\max}\;
\tau_{m,\xi,k}^{(\ell)}.
\label{eq:app_llcvl_modality_vote}
\end{equation}

We additionally obtain a modality-aggregated decision from every fold for
which all modalities are valid. Specifically, we first average the
reliability and view discrepancy across modalities,
\begin{equation}
\overline{\kappa}_{\xi,k}^{(\ell)}
=
\frac{1}{|\mathcal{M}|}
\sum_{m\in\mathcal{M}}
\kappa_{m,\xi,k}^{(\ell)},
\qquad
\overline{\delta}_{\xi,k}^{(\ell)}
=
\frac{1}{|\mathcal{M}|}
\sum_{m\in\mathcal{M}}
\delta_{m,\xi,k}^{(\ell)},
\label{eq:app_llcvl_macro_statistics}
\end{equation}
and apply Equation~\ref{eq:llcvl_transition_score} to these averaged
statistics to obtain $\overline{\tau}_{\xi,k}^{(\ell)}$. The corresponding
macro-level vote is
\begin{equation}
b_{\xi,k}^{\mathrm{macro}}
=
\underset{\ell\in\{1,\ldots,L-1\}}{\arg\max}\;
\overline{\tau}_{\xi,k}^{(\ell)}.
\label{eq:app_llcvl_macro_vote}
\end{equation}

Let $V_{\mathrm{macro}}(\ell)$ and $V_m(\ell)$ denote the numbers of
macro-level and modality-specific votes received by boundary $\ell$,
respectively. The candidate boundary is determined by
\begin{equation}
\ell_{\mathrm{cand}}
=
\underset{\ell\in\{1,\ldots,L-1\}}{\arg\max}\;
V_{\mathrm{macro}}(\ell).
\label{eq:app_llcvl_candidate}
\end{equation}
Ties are resolved deterministically in favor of the shallower boundary.

\paragraph{Consensus gate and activation.}
Let $N_{\mathrm{macro}}$ be the number of valid macro-level decisions,
$N_m$ the number of valid decisions for modality $m$, and
$N_{\mathrm{mod}}=\sum_{m\in\mathcal{M}}N_m$. The candidate passes the
consensus gate only if
\begin{equation}
\begin{aligned}
V_{\mathrm{macro}}(\ell_{\mathrm{cand}})
&\geq
\left\lceil0.8N_{\mathrm{macro}}\right\rceil,\\
V_m(\ell_{\mathrm{cand}})
&\geq
\left\lceil\tfrac{2}{3}N_m\right\rceil,
\qquad \forall m\in\mathcal{M},\\
\sum_{m\in\mathcal{M}}V_m(\ell_{\mathrm{cand}})
&\geq
\left\lceil0.8N_{\mathrm{mod}}\right\rceil.
\end{aligned}
\label{eq:app_llcvl_consensus_gate}
\end{equation}
With three partition seeds and five folds, a complete epoch produces
$N_{\mathrm{macro}}=15$ macro decisions and $N_m=15$ decisions per
modality. The corresponding thresholds are therefore $12$ macro votes,
$10$ votes for every modality, and $36$ modality-specific votes in total.

Boundary scoring begins at epoch $5$. A boundary is accepted only when the
same candidate passes the consensus gate for three consecutive epochs. If
this condition is satisfied after epoch $e$, the selected boundary
$\ell^\star$ is activated from epoch $e+1$. Cross-view supervision is then
applied to $\mathbf{z}^{(\ell^\star)}$, namely the output of block
$\ell^\star$ and the input to block $\ell^\star+1$. Before activation, the
LLCVL loss weight is zero. After activation, it is linearly increased over
five epochs according to
\begin{equation}
\gamma_e
=
\min\!\left(
1,\,
\frac{e-e_{\mathrm{act}}+1}{5}
\right),
\qquad e\geq e_{\mathrm{act}},
\label{eq:app_llcvl_loss_ramp}
\end{equation}
where $e_{\mathrm{act}}$ is the activation epoch and
$\lambda_{\mathrm{V}}\gamma_e$ is the effective LLCVL weight. If no
candidate satisfies the stability criterion by epoch $30$, boundary
selection is terminated and LLCVL remains disabled. All localization
statistics are detached from the computational graph, so this selection
procedure does not directly optimize the encoder.

\section{Expansion of the Bidirectional LLCVL Objective}
\label{app:llcvl_bidirectional_loss}

For modality $m$ at iteration $t$, let
$N_m^{(t)}=|\mathcal{Y}_m^{(t)}|$ and arrange the valid identities as
$\mathcal{Y}_m^{(t)}=\{y_1,\ldots,y_{N_m^{(t)}}\}$. The Ground and Aerial
prototype collections follow the same identity ordering. For brevity, let
\begin{equation}
C_{jk}
=
\mathbf{C}_m^{(t)}(y_j,y_k)
=
\left(\mathbf{g}_{y_j,m}^{(t)}\right)^\top
\mathbf{a}_{y_k,m}^{(t)}.
\label{eq:app_llcvl_similarity_entry}
\end{equation}
Because both prototypes are $\ell_2$-normalized, $C_{jk}$ is their cosine
similarity. The diagonal entry $C_{jj}$ compares Ground and Aerial
prototypes of the same identity $y_j$, whereas $C_{jk}$ with $j\neq k$
compares different identities.

For Ground-to-Aerial retrieval, each Ground prototype
$\mathbf{g}_{y_j,m}^{(t)}$ is treated as a query and all Aerial prototypes
are treated as candidates. The probability assigned to Aerial identity
$y_k$ is
\begin{equation}
P_m^{\mathrm{G}\rightarrow\mathrm{A}}(y_k\mid y_j)
=
\frac{
\exp(C_{jk}/T)
}{
\sum_{r=1}^{N_m^{(t)}}\exp(C_{jr}/T)
}.
\label{eq:app_llcvl_ground_aerial_probability}
\end{equation}
The correct candidate has $k=j$, yielding
\begin{equation}
\mathcal{L}_m^{(t,\mathrm{G}\rightarrow\mathrm{A})}
=
-\frac{1}{N_m^{(t)}}
\sum_{j=1}^{N_m^{(t)}}
\log
\frac{
\exp(C_{jj}/T)
}{
\sum_{k=1}^{N_m^{(t)}}\exp(C_{jk}/T)
}.
\label{eq:app_llcvl_ground_aerial_loss}
\end{equation}
Thus, the first cross-entropy term in
Equation~\ref{eq:llcvl_bidirectional_loss} performs classification over
each row of $\mathbf{C}_m^{(t)}$.

For the reverse direction, each Aerial prototype is treated as a query and
the Ground prototypes become its candidates. The corresponding probability
is
\begin{equation}
P_m^{\mathrm{A}\rightarrow\mathrm{G}}(y_k\mid y_j)
=
\frac{
\exp(C_{kj}/T)
}{
\sum_{r=1}^{N_m^{(t)}}\exp(C_{rj}/T)
},
\label{eq:app_llcvl_aerial_ground_probability}
\end{equation}
and the Aerial-to-Ground loss is
\begin{equation}
\mathcal{L}_m^{(t,\mathrm{A}\rightarrow\mathrm{G})}
=
-\frac{1}{N_m^{(t)}}
\sum_{j=1}^{N_m^{(t)}}
\log
\frac{
\exp(C_{jj}/T)
}{
\sum_{k=1}^{N_m^{(t)}}\exp(C_{kj}/T)
}.
\label{eq:app_llcvl_aerial_ground_loss}
\end{equation}
This is equivalent to applying row-wise cross-entropy to
$(\mathbf{C}_m^{(t)})^\top/T$. Consequently,
\begin{equation}
\mathcal{L}_m^{(t)}
=
\frac{1}{2}
\left(
\mathcal{L}_m^{(t,\mathrm{G}\rightarrow\mathrm{A})}
+
\mathcal{L}_m^{(t,\mathrm{A}\rightarrow\mathrm{G})}
\right).
\label{eq:app_llcvl_expanded_bidirectional_loss}
\end{equation}
Minimizing this objective increases the diagonal same-identity similarities
relative to the off-diagonal cross-identity similarities in both retrieval
directions. A modality contributes to the objective only when
$N_m^{(t)}\geq2$, ensuring that every query has one positive identity and
at least one cross-identity negative.

\section{Additional Experimental Results}
\label{app:additional_results}

\subsection{Hyperparameter sensitivity analysis}
\label{app:hyperparameter_sensitivity}

We analyze the sensitivity of OSFAL to the coefficients of its two
auxiliary objectives. Specifically, $\lambda_{\mathrm{O}}$ controls the
OCSFA consistency loss, while $\lambda_{\mathrm{V}}$ controls the LLCVL
cross-view contrastive loss. We vary
$\lambda_{\mathrm{O}}\in\{0.025,0.05,0.10,0.20\}$ and
$\lambda_{\mathrm{V}}\in\{0,0.025,0.05,0.10\}$ on WHU-MARS-1000,
while keeping the remaining training and evaluation settings unchanged.

\begin{figure}[t]
    \centering
    \includegraphics[width=\linewidth]{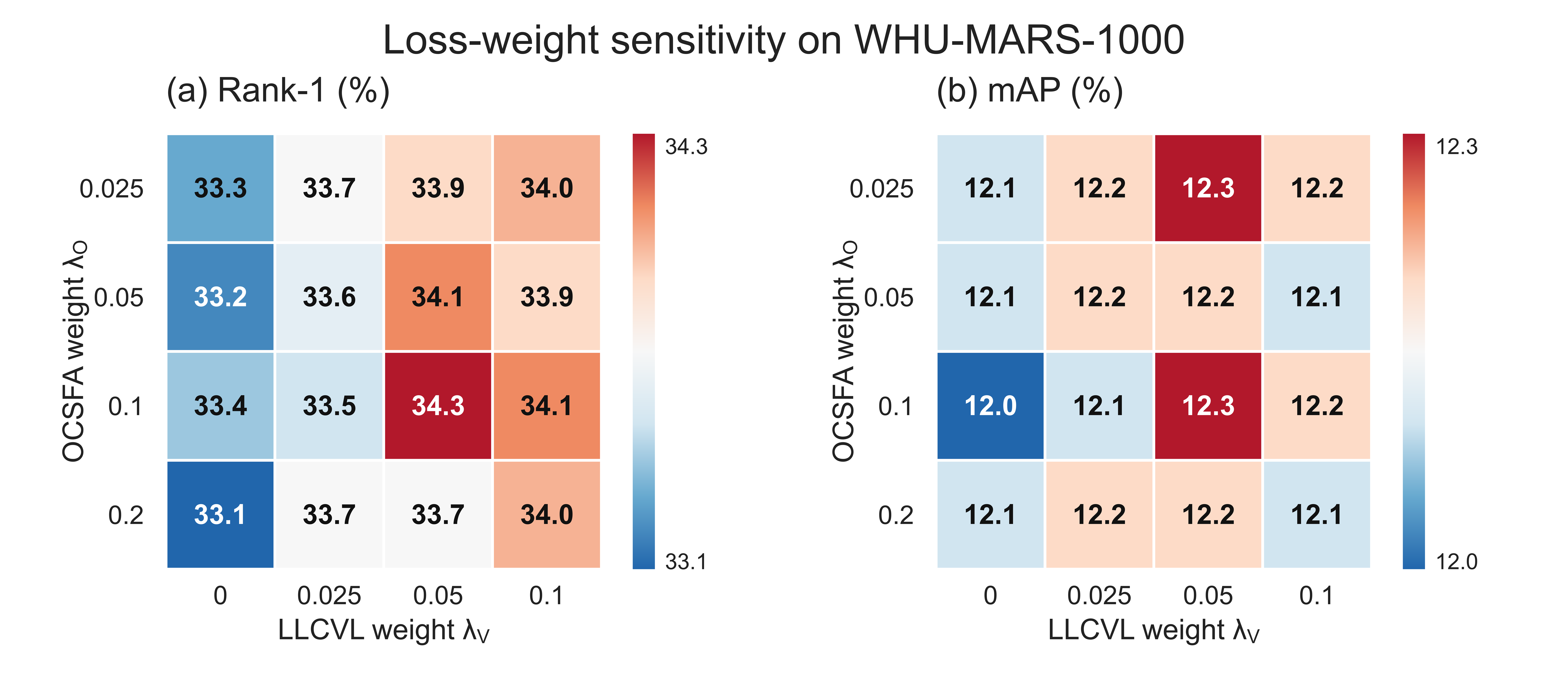}
    \caption{Sensitivity of Rank-1 and mAP to the OCSFA and LLCVL
    loss weights on WHU-MARS-1000. Rows correspond to the OCSFA
    coefficient $\lambda_{\mathrm{O}}$, and columns correspond to the
    LLCVL coefficient $\lambda_{\mathrm{V}}$. Blue and red indicate
    lower and higher performance, respectively.}
    \label{fig:loss_weight_sensitivity}
\end{figure}

Figure~\ref{fig:loss_weight_sensitivity} shows that OSFAL is relatively
stable across the evaluated coefficient combinations. Rank-1 varies from
33.1\% to 34.3\%, while mAP remains between 12.0\% and 12.3\%.
When $\lambda_{\mathrm{O}}=0.10$, increasing
$\lambda_{\mathrm{V}}$ from $0$ to $0.05$ improves Rank-1 from 33.4\%
to 34.3\% and mAP from 12.0\% to 12.3\%. A further increase to
$\lambda_{\mathrm{V}}=0.10$ slightly reduces the performance, suggesting
that an excessively strong cross-view objective may interfere with the
overall identity-discriminative representation.

Similarly, with $\lambda_{\mathrm{V}}=0.05$, increasing
$\lambda_{\mathrm{O}}$ from $0.025$ to $0.10$ raises Rank-1 from
33.9\% to 34.3\%. Increasing it further to $0.20$ reduces Rank-1 to
33.7\%, indicating that moderate spectral consistency is preferable to
over-regularizing the canonicalized representations. The default setting
$(\lambda_{\mathrm{O}},\lambda_{\mathrm{V}})=(0.10,0.05)$ achieves the
highest Rank-1 of 34.3\% and a joint-highest mAP of 12.3\%. We therefore
use this coefficient combination in all main experiments.

Overall, OSFAL is not highly sensitive to either coefficient and remains
robust to moderate hyperparameter perturbations, which cause only limited
performance degradation.

\subsection{Modality-pair retrieval results}
\label{app:modality_pair_results}

We further evaluate all nine query--gallery combinations of RGB,
NIR, and TIR on WHU-MARS-1000. For each combination, the query
and gallery sets are restricted to the specified spectral modalities,
while retaining both Ground and Aerial observations. Thus,
same-spectral retrieval still involves view variation.
Both methods use their fixed AS-ReID-trained Epoch-120 checkpoints
without additional training.

As shown in Table~\ref{tab:modality-pair-comparison}, OSFAL improves
Rank-1 in seven of the nine combinations, mAP in eight, and mINP
in all nine. The largest Rank-1 gains occur in same-spectral
retrieval; in particular, NIR-to-NIR Rank-1 increases from
27.82\% to 33.40\%.
Cross-spectral improvements vary by direction: all three metrics
improve for RGB-to-NIR, NIR-to-RGB, and RGB-to-TIR retrieval.
However, Rank-1 decreases from 6.98\% to 6.60\% for NIR-to-TIR
and from 8.24\% to 7.17\% for TIR-to-NIR, despite improvements
in mAP and mINP. TIR-to-RGB mAP also decreases slightly,
from 5.89\% to 5.86\%.

\begin{table}[t]
\centering
\caption{Modality-pair retrieval results (\%) on WHU-MARS-1000.
UAD denotes our reproduced baseline. The better result for each
metric within each query--gallery combination is bold.}
\label{tab:modality-pair-comparison}
\begingroup
\small
\setlength{\tabcolsep}{7pt}
\renewcommand{\arraystretch}{1.08}
\begin{tabular}{@{}lrrrrrr@{}}
\toprule
\multirow{2}{*}{Query $\rightarrow$ Gallery}
& \multicolumn{3}{c}{UAD (Baseline)}
& \multicolumn{3}{c}{OSFAL (Ours)} \\
\cmidrule(lr){2-4}\cmidrule(l){5-7}
& R-1 & mAP & mINP & R-1 & mAP & mINP \\
\midrule
$\mathrm{RGB}\rightarrow\mathrm{RGB}$
& 40.80 & 26.37 & 5.01
& \textbf{45.39} & \textbf{30.30} & \textbf{6.22} \\
$\mathrm{RGB}\rightarrow\mathrm{NIR}$
& 26.23 & 15.96 & 2.28
& \textbf{27.17} & \textbf{17.33} & \textbf{2.51} \\
$\mathrm{RGB}\rightarrow\mathrm{TIR}$
& 6.89 & 5.59 & 1.12
& \textbf{7.63} & \textbf{5.88} & \textbf{1.13} \\
\midrule
$\mathrm{NIR}\rightarrow\mathrm{RGB}$
& 24.64 & 15.62 & 2.85
& \textbf{25.57} & \textbf{16.96} & \textbf{3.16} \\
$\mathrm{NIR}\rightarrow\mathrm{NIR}$
& 27.82 & 16.75 & 2.44
& \textbf{33.40} & \textbf{19.92} & \textbf{2.90} \\
$\mathrm{NIR}\rightarrow\mathrm{TIR}$
& \textbf{6.98} & 5.26 & 1.04
& 6.60 & \textbf{5.38} & \textbf{1.11} \\
\midrule
$\mathrm{TIR}\rightarrow\mathrm{RGB}$
& 7.73 & \textbf{5.89} & 1.31
& \textbf{8.52} & 5.86 & \textbf{1.35} \\
$\mathrm{TIR}\rightarrow\mathrm{NIR}$
& \textbf{8.24} & 5.25 & 1.00
& 7.17 & \textbf{5.33} & \textbf{1.05} \\
$\mathrm{TIR}\rightarrow\mathrm{TIR}$
& 20.66 & 13.56 & 2.33
& \textbf{24.92} & \textbf{15.81} & \textbf{2.62} \\
\bottomrule
\end{tabular}
\endgroup
\end{table}

\subsection{Analysis of learned orthogonal transformations}
\label{app:orthogonal_analysis}

We analyze the modality transformations learned by OSFAL on
WHU-MARS-1000 using the Epoch-120 checkpoint. The feature dimension is
$d=768$, and RGB is the reference modality. Our analysis addresses three
questions: how strongly the learned NIR and TIR maps rotate the feature
space, where these adjustments are concentrated, and which properties
of the feature distribution are preserved by canonicalization.

\subsubsection{Rotation spectrum}

A two-dimensional rotation is described by a single angle. In higher
dimensions, a rotation can be decomposed into rotations acting in
mutually orthogonal two-dimensional planes, with potentially different
angles in different planes. The rotation spectrum collects these angles
and describes how strongly the transformation acts across the feature
space.

The learned map is constructed using the Cayley transform:
\begin{equation}
    \mathbf{R}_m
    =
    (\mathbf{I}_d+\mathbf{A}_m)^{-1}
    (\mathbf{I}_d-\mathbf{A}_m),
    \qquad
    \mathbf{A}_m^\top=-\mathbf{A}_m.
\end{equation}
Since $\mathbf{A}_m$ is real and skew-symmetric, its eigenvalues are
purely imaginary. Let $\mathrm{i}a_{m,j}$ be one such eigenvalue, where
$a_{m,j}\in\mathbb{R}$ and $\mathrm{i}^2=-1$, and let $\mathbf{v}$
be a corresponding complex eigenvector. Then
\begin{equation}
    (\mathbf{I}_d\pm\mathbf{A}_m)\mathbf{v}
    =
    (1\pm\mathrm{i}a_{m,j})\mathbf{v}.
\end{equation}
The corresponding eigenvalue of $\mathbf{R}_m$ is therefore
\begin{equation}
    \lambda_j(\mathbf{R}_m)
    =
    \frac{1-\mathrm{i}a_{m,j}}
         {1+\mathrm{i}a_{m,j}}
    =
    \exp\!\left(-2\mathrm{i}\arctan a_{m,j}\right).
    \label{eq:ocsfa_analysis_cayley_spectrum}
\end{equation}
Its magnitude is one, so every eigenvalue lies on the unit circle.
Nonreal eigenvalues occur in conjugate pairs, with each pair describing
a rotation in a two-dimensional plane. The absolute rotation angles are
\begin{equation}
    \vartheta_{m,j}
    =
    2\arctan|a_{m,j}|
    \in[0,\pi).
\end{equation}
Each rotation plane contributes two equal absolute angles to the full
spectrum. The conjugate eigenvalues have unit product, and any real
eigenvalues are $+1$. Consequently, $\det(\mathbf{R}_m)=1$: this
parameterization produces rotations without reflections. An eigenvalue
of $-1$, corresponding to an angle of $\pi$, is not attained at finite
parameter values~\citep{helfrich2018orthogonal}.

For numerical analysis, we recover the angles from the singular values
$\sigma_{m,j}$ of $\mathbf{R}_m-\mathbf{I}_d$ using
$\vartheta_{m,j}=2\arcsin(\sigma_{m,j}/2)$, as derived below.
Figure~\ref{fig:ocsfa_orthogonal_spectrum}(a) plots the absolute angles
in descending order. The NIR and TIR maps have mean angles of
$13.25^\circ$ and $18.37^\circ$, with maximum angles of
$61.86^\circ$ and $83.25^\circ$, respectively.

These results show that the learned TIR map makes larger rotational
adjustments on average, while both maps apply stronger adjustments to
some subspaces than to others. The reported angles characterize the
matrices themselves. They are not the average angular changes of
individual sample features, which also depend on how those features
are distributed across the rotation planes.

\subsubsection{Concentration of transformation energy}

The rotation spectrum describes the strength of the adjustments.
We next examine whether these adjustments are spread across many
directions or concentrated in a smaller subset.

Every orthogonal matrix has unit singular values, so the singular
values of $\mathbf{R}_m$ itself cannot distinguish a weak rotation
from a strong one. Instead, we analyze
\begin{equation}
    \mathbf{D}_m=\mathbf{R}_m-\mathbf{I}_d.
\end{equation}
The identity matrix leaves every feature unchanged. Thus,
$\mathbf{D}_m$ measures the change introduced by the learned rotation.

Using $\mathbf{R}_m^\top\mathbf{R}_m=\mathbf{I}_d$, we obtain
\begin{equation}
\begin{aligned}
    \mathbf{D}_m^\top\mathbf{D}_m
    &=
    (\mathbf{R}_m^\top-\mathbf{I}_d)
    (\mathbf{R}_m-\mathbf{I}_d) \\
    &=
    2\mathbf{I}_d-\mathbf{R}_m-\mathbf{R}_m^\top.
\end{aligned}
\label{eq:ocsfa_analysis_displacement_gram}
\end{equation}
For a rotation angle $\vartheta_{m,j}$, the corresponding eigenvalue
of this matrix is
\begin{equation}
    2-2\cos\vartheta_{m,j}
    =
    4\sin^2(\vartheta_{m,j}/2).
\end{equation}
The singular values of $\mathbf{D}_m$ therefore satisfy
\begin{equation}
    \sigma_{m,j}
    =
    2\sin(\vartheta_{m,j}/2),
    \qquad
    \vartheta_{m,j}
    =
    2\arcsin(\sigma_{m,j}/2).
    \label{eq:ocsfa_analysis_displacement_spectrum}
\end{equation}
Larger singular values correspond to directions with larger changes.

After sorting the singular values in descending order, we define
\begin{equation}
    E_m(r)
    =
    \frac{\sum_{j=1}^{r}\sigma_{m,j}^2}
         {\sum_{j=1}^{d}\sigma_{m,j}^2},
    \qquad
    r_{m,0.90}
    =
    \min\{r:E_m(r)\geq0.90\}.
    \label{eq:ocsfa_analysis_energy}
\end{equation}
Here, $E_m(r)$ measures the proportion of the total squared matrix
change accounted for by the leading $r$ singular directions.
Equivalently, $1-E_m(r)$ is the relative squared Frobenius error of
the best rank-$r$ approximation to $\mathbf{D}_m$.

\begin{figure}[t]
    \centering
    \includegraphics[width=\linewidth]{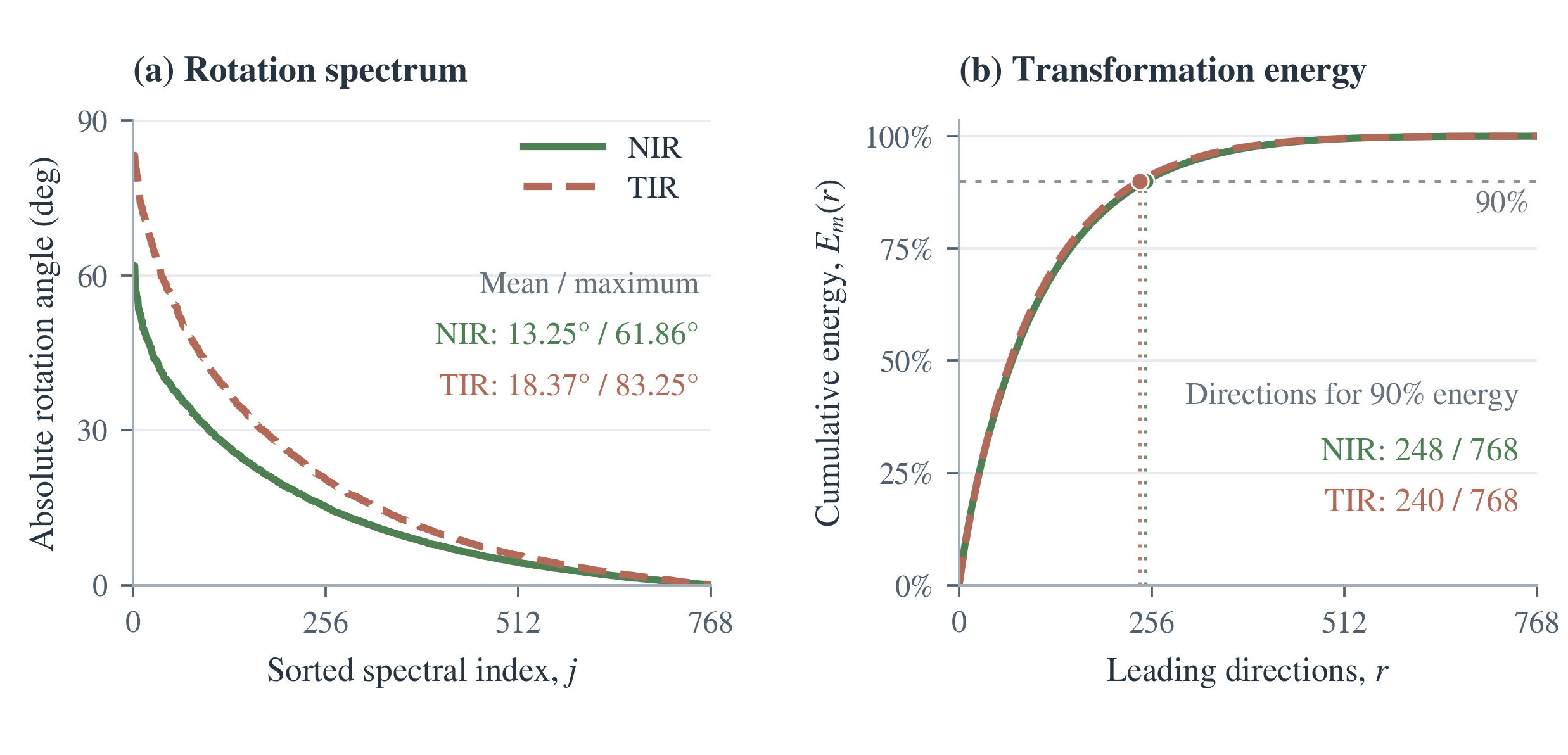}
    \caption{Analysis of the learned NIR and TIR rotations on
    WHU-MARS-1000. (a) Absolute rotation angles sorted in descending
    order; each rotation plane contributes two equal angles.
    (b) Cumulative transformation energy computed from
    $\mathbf{R}_m-\mathbf{I}_d$. The markers show that 248 directions
    for NIR and 240 for TIR account for 90\% of the total energy.
    The RGB reference map is the identity and is omitted.}
    \label{fig:ocsfa_orthogonal_spectrum}
\end{figure}

As shown in Figure~\ref{fig:ocsfa_orthogonal_spectrum}(b), 248 directions
for NIR and 240 for TIR account for 90\% of their respective
transformation energies. Thus, approximately one third of the
768 directions account for most of the transformation, while the
remaining directions contribute smaller adjustments. Both displacement
matrices nevertheless have numerical rank 768 at a singular-value
threshold of $10^{-6}$.

These singular directions are combinations of the original feature
coordinates, rather than a selected subset of feature dimensions.
The energy percentage describes the matrix change; it does not measure
the proportion of identity information or retrieval performance retained.
The normalized orthogonality residual
$\|\mathbf{R}_m^\top\mathbf{R}_m-\mathbf{I}_d\|_F/\sqrt{d}$
is $7.96\times10^{-7}$ for NIR and $7.54\times10^{-7}$ for TIR,
confirming that the implemented maps satisfy orthogonality to high
numerical precision.

\subsubsection{Covariance structure under canonicalization}

The preceding analysis describes the learned matrices. We now examine
their effect on the feature distribution. Intuitively, the features of
one modality form a cloud of points. Its covariance describes how widely
the points spread along different directions. We show that
canonicalization can change the position and orientation of this cloud
while preserving its principal variances.

Consider the fixed affine transformation
\begin{equation}
    \widetilde{\mathbf{z}}
    =
    \mathbf{R}_m^\top
    (\mathbf{z}-\boldsymbol{\mu}_m)
    +
    \boldsymbol{\mu}_{m_{\mathrm{ref}}},
    \label{eq:ocsfa_analysis_affine_map}
\end{equation}
where $\boldsymbol{\mu}_m$ and
$\boldsymbol{\mu}_{m_{\mathrm{ref}}}$ are the stored modality means.
Let
\begin{equation}
    \boldsymbol{\nu}_m
    =
    \mathbb{E}[\mathbf{z}\mid m]
\end{equation}
denote the population feature mean, and let
\begin{equation}
    \boldsymbol{\Sigma}_m
    =
    \mathbb{E}\!\left[
        (\mathbf{z}-\boldsymbol{\nu}_m)
        (\mathbf{z}-\boldsymbol{\nu}_m)^\top
        \mid m
    \right]
\end{equation}
be the population covariance, assumed finite. We use
$\boldsymbol{\nu}_m$ to distinguish the population mean from its
running estimate $\boldsymbol{\mu}_m$.

\paragraph{Preservation of principal variances.}
The transformed covariance satisfies
\begin{equation}
    \widetilde{\boldsymbol{\Sigma}}_m
    =
    \mathbf{R}_m^\top
    \boldsymbol{\Sigma}_m
    \mathbf{R}_m,
    \qquad
    \lambda_j(\widetilde{\boldsymbol{\Sigma}}_m)
    =
    \lambda_j(\boldsymbol{\Sigma}_m).
    \label{eq:ocsfa_analysis_covariance_similarity}
\end{equation}
The eigenvalues of a covariance matrix are the variances along its
principal axes. This equality therefore states that these variances
remain unchanged after canonicalization.

\emph{Proof.}
Taking the conditional expectation of
Equation~\ref{eq:ocsfa_analysis_affine_map} gives
\begin{equation}
    \widetilde{\boldsymbol{\nu}}_m
    =
    \mathbf{R}_m^\top
    (\boldsymbol{\nu}_m-\boldsymbol{\mu}_m)
    +
    \boldsymbol{\mu}_{m_{\mathrm{ref}}}.
\end{equation}
Subtracting this mean from the transformed feature cancels both
translation terms:
\begin{equation}
    \widetilde{\mathbf{z}}
    -
    \widetilde{\boldsymbol{\nu}}_m
    =
    \mathbf{R}_m^\top
    (\mathbf{z}-\boldsymbol{\nu}_m).
\end{equation}
Substitution into the covariance definition yields
\begin{equation}
\begin{aligned}
    \widetilde{\boldsymbol{\Sigma}}_m
    &=
    \mathbb{E}\!\left[
        \mathbf{R}_m^\top
        (\mathbf{z}-\boldsymbol{\nu}_m)
        (\mathbf{z}-\boldsymbol{\nu}_m)^\top
        \mathbf{R}_m
        \mid m
    \right] \\
    &=
    \mathbf{R}_m^\top
    \boldsymbol{\Sigma}_m
    \mathbf{R}_m.
\end{aligned}
\end{equation}
Write the eigendecomposition of the original covariance as
\begin{equation}
    \boldsymbol{\Sigma}_m
    =
    \mathbf{U}_m
    \boldsymbol{\Lambda}_m
    \mathbf{U}_m^\top,
\end{equation}
where $\mathbf{U}_m$ contains orthonormal eigenvectors and
$\boldsymbol{\Lambda}_m$ contains the corresponding eigenvalues.
Then
\begin{equation}
    \widetilde{\boldsymbol{\Sigma}}_m
    =
    (\mathbf{R}_m^\top\mathbf{U}_m)
    \boldsymbol{\Lambda}_m
    (\mathbf{R}_m^\top\mathbf{U}_m)^\top.
\end{equation}
The transformed eigenvectors remain orthonormal because
\begin{equation}
\begin{aligned}
    (\mathbf{R}_m^\top\mathbf{U}_m)^\top
    (\mathbf{R}_m^\top\mathbf{U}_m)
    &=
    \mathbf{U}_m^\top
    \mathbf{R}_m\mathbf{R}_m^\top
    \mathbf{U}_m \\
    &=
    \mathbf{I}_d.
\end{aligned}
\end{equation}
Thus, the transformed covariance has the same eigenvalues, proving
Equation~\ref{eq:ocsfa_analysis_covariance_similarity}.

Geometrically, canonicalization moves the feature cloud and rotates
its principal axes without stretching or compressing it. For example,
an elongated cloud remains equally elongated after the transformation,
although its orientation can change. The total variance and covariance
rank are also preserved. This explains how OCSFA adjusts modality
coordinates while retaining the geometry within each modality before
normalization.

\section{Additional visulizations}
\label{app:vis}

\subsection{Feature distance distribution}

\begin{figure}[t]
    \centering
    \includegraphics[width=\textwidth]{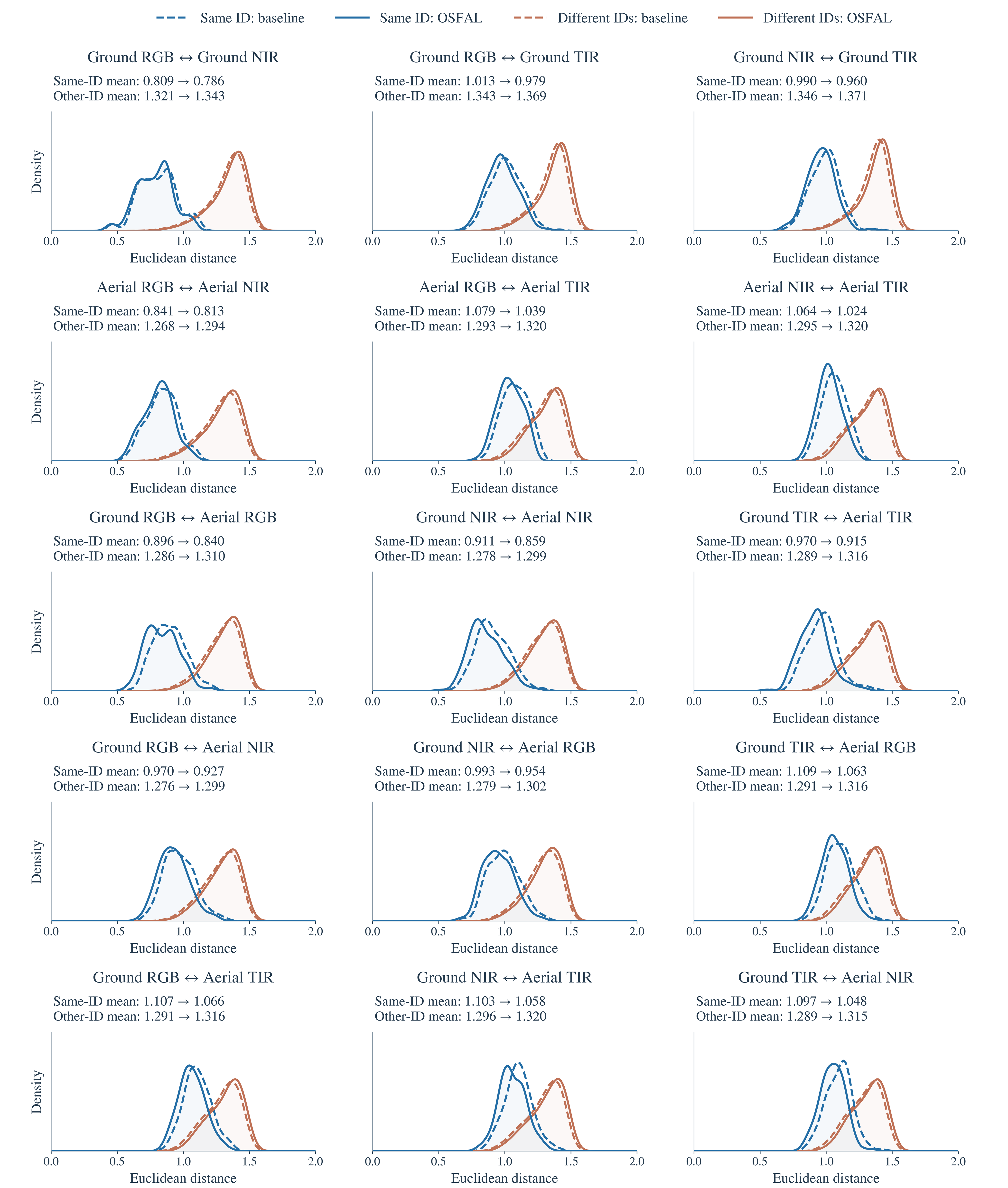}
    \caption{Euclidean-distance distributions of selected
    prototype pairs across modality--view conditions.
    Dashed and solid curves denote the baseline and OSFAL,
    respectively.}
    \label{fig:feature_distance}
\end{figure}

Figure~\ref{fig:feature_distance} compares the Euclidean-distance distributions of the baseline and OSFAL across all 15 pairwise combinations of the six modality--view conditions. Each prototype is constructed by averaging the normalized features within an identity--modality--view cell, followed by $\ell_2$ normalization of the resulting mean. Euclidean distances are then computed between prototypes from different modality--view conditions to characterize same-identity and different-identity relationships.

The blue distributions correspond to same-identity prototype pairs, whereas the orange distributions represent different-identity pairs. Dashed and solid curves denote the baseline and OSFAL, respectively. Across all modality--view condition pairs, OSFAL consistently shifts the same-identity distributions toward smaller distances while moving the different-identity distributions toward larger distances. This simultaneous reduction in intra-identity distances and enlargement of inter-identity distances indicates that OSFAL produces a more compact and discriminative embedding space across heterogeneous modality and viewpoint conditions. For example, for the Ground RGB $\leftrightarrow$ Aerial RGB pair, the mean same-identity distance decreases from 0.896 to 0.840, whereas the mean different-identity distance increases from 1.286 to 1.310.

\begin{figure}[t]
    \centering
    \includegraphics[width=\textwidth]{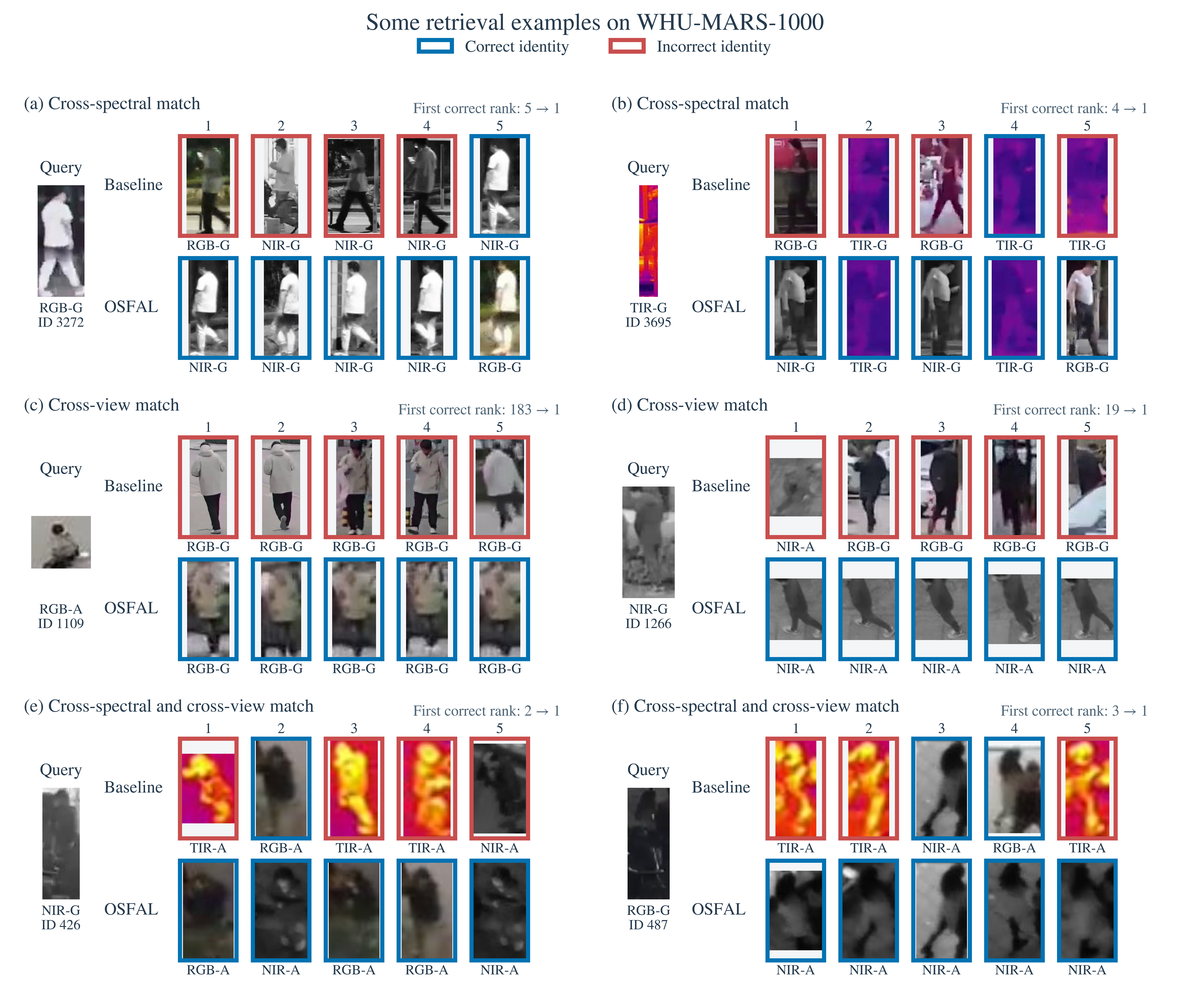}
    \caption{Top-5 retrieval comparison on WHU-MARS-1000.
    Panels (a,b), (c,d), and (e,f) show selected improvements
    involving spectral changes, view changes, and both,
    respectively. Each case shows the baseline above OSFAL.
    Blue and red borders indicate correct and incorrect
    identities. G denotes Ground and A denotes Aerial.}
    \label{fig:qualitative_retrieval}
\end{figure}

\subsection{Qualitative retrieval illustration}
\label{app:qualitative_retrieval}

Figure~\ref{fig:qualitative_retrieval} compares the Top-5 retrieval
results of the baseline and OSFAL on WHU-MARS-1000. Both models
use the same queries and the complete mixed-scenario gallery,
with same-camera images excluded. We present six improvement
cases covering cross-spectral matching, cross-view matching,
and matching across both factors. Blue and red borders indicate
correct and incorrect identities, respectively; G and A denote
Ground and Aerial views.

In panels (a) and (b), OSFAL retrieves correct cross-spectral
matches at Rank-1, whereas the baseline ranks its first correct
match at positions 5 and 4. Panels (c) and (d) illustrate
cross-view improvements, with the first correct match moving
from positions 183 and 19 to Rank-1. Panels (e) and (f) further
show successful matches when both the spectral modality and
view differ from the query. Across these six examples, all
Top-5 results returned by OSFAL belong to the query identity.
These cases illustrate how the retrieval improvements manifest
in individual rankings under heterogeneous sensing conditions.

\end{document}